\documentclass[]{fairmeta}

\usepackage{amssymb}
\usepackage{wrapfig}

\title{Residual Stream Expansion in Practice: Costs, Trade-offs, and Embedding Skip Connections}

\author[1,2,*]{Natalie Abreu}
\author[1]{Artidoro Pagnoni}
\author[1,]{Maryam Fazel-Zarandi}
\author[1,]{Mike Lewis}
\author[1,]{Shruti Bhosale}
\author[1,\dagger]{Sujan Gonugondla}
\author[1,\dagger]{Shashank Rajput}

\affiliation[1]{FAIR at Meta}
\affiliation[2]{Harvard University}

\contribution[*]{Work done at Meta}
\contribution[\dagger]{Joint last author}

\abstract{
Recent methods such as Hyper-Connections, Attention Residuals, and Gated Residuals expand the transformer residual stream with additional capacity or explicit access to earlier layers and improve model quality. However, they add memory, memory-traffic, or compute overhead that grows with the added capacity, and keeping it low often requires substantial kernel and infrastructure engineering. We compare mHC, Block AttnRes, and Gated Residuals under a common setup, scaling models from 300M to 6B parameters, and discuss the practical trade-offs of each. In addition, we study Embedding Skip Connections (ESC), which add the normalized token embedding to every layer through one learned scalar per layer, motivated by the observation in each of the original papers that the learned connections make substantial use of the token embedding or early-layer outputs. ESC takes a few lines of code and adds negligible overhead, and on its own matches the baseline with about 11\% fewer training FLOPs. It also lets residual stream expansion reach the same quality at lower computational cost: two-stream mHC with ESC matches four-stream mHC with about half the step-time overhead and 40\% less memory overhead, and can similarly be composed with Gated and Attention Residuals respectively.}

\correspondence{Shashank Rajput at \email{shashankrajput@meta.com}}

\begin{document}

\maketitle

\section{Introduction}
\label{section:intro}

Residual connections \citep{he2015deepresiduallearningimage} are a core component of the transformer architecture \citep{vaswani2017attention} and of essentially every large language model built on it. Each sublayer, i.e., the attention or feed-forward (FFN) layer within a transformer block, adds its output to a running hidden state, the \emph{residual stream}, so that the input to a layer is the token embedding plus the sum of all earlier sublayer outputs. This identity path lets gradients reach early layers unimpeded, which is what makes it possible to train networks with hundreds of layers \citep{he2016identitymappings}. The same stream also determines what information each layer can access: every layer reads a single $d$-dimensional vector in which the token embedding and all previous layer outputs are mixed together.

\begin{figure}[htp]
    \centering
    \includegraphics[width=\linewidth]{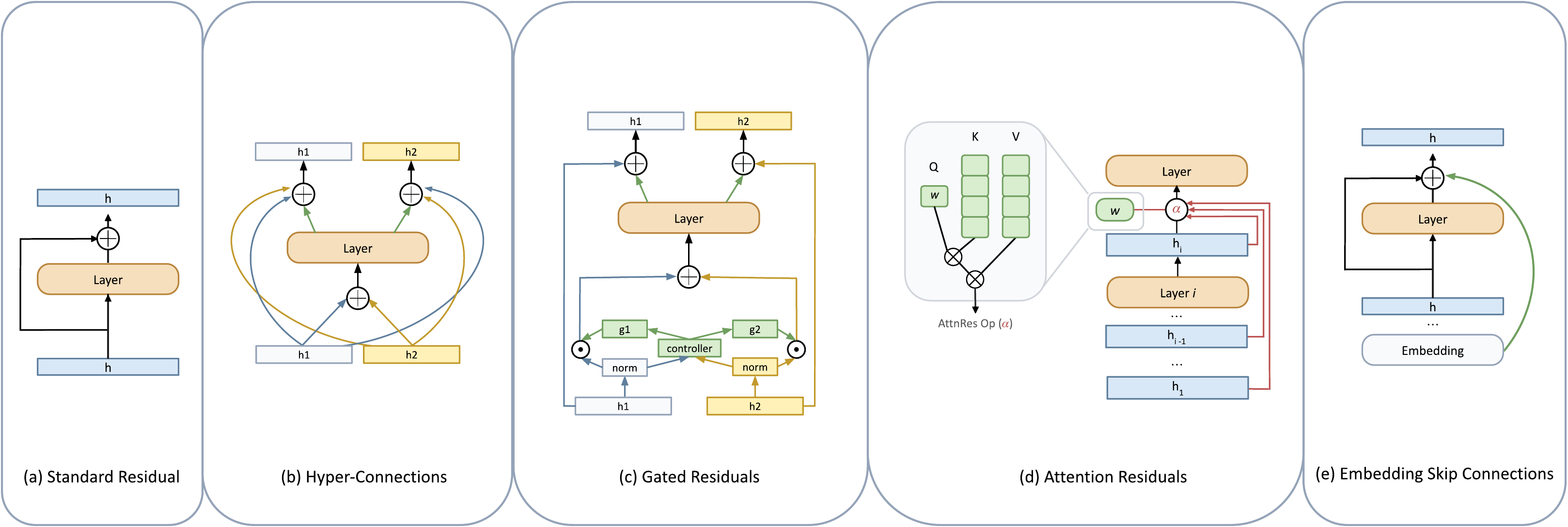}
    \caption{Residual stream methods. (a) Standard residual connection: each layer adds its output to a single hidden state $h$. (b) Hyper-Connections, shown with $n=2$ streams: each layer reads a learned combination of the streams, writes its output back to each of them, and mixes the streams. (c) Gated Residuals, shown with $n=2$ streams: each layer learns an elementwise input-dependent gate and writes the scaled layer output back to each stream. (d) Attention Residuals: each layer reads a softmax-weighted combination of earlier layer outputs, using a learned per-layer query $w$. (e) Embedding Skip Connections (ESC): the normalized token embedding is added to the residual stream at every layer through one learned scalar per layer.}
    \label{fig:residual_variants}
\end{figure}

Subsequent work largely keep this structure, refining where normalization is placed and how strongly each layer contributes. The original transformer normalized after each residual addition (post-norm) \citep{vaswani2017attention}, while most modern language models instead normalize the sublayer input (pre-norm) \citep{xiong2020layernormalizationtransformerarchitecture,touvron2023llama,yang2025qwen3,openai2025gptoss}. Some recent models also normalize the sublayer output, either in addition to the input, as in Gemma~2 \citep{gemma2} and Muse Glimmer \citep{museglimmerteam2026museglimmer30b}, or instead of it, as in OLMo~2 \citep{olmo2}. Other work scales or gates each layer's contribution to the stream \citep{srivastava2015highwaynetworks,bachlechner2020rezeroneedfast,touvron2021goingdeeperimagetransformers,wang2022deepnetscalingtransformers1000}. All of these change how each layer writes to the stream, but the stream itself remains a single $d$-dimensional vector.

More recent work changes the stream itself. Hyper-Connections \citep{zhu2025hyperconnections} replace the single stream with $n$ parallel streams and learn how each layer reads from, writes to, and mixes them. Manifold-Constrained Hyper-Connections (mHC) \citep{xie2026mhcmanifoldconstrainedhyperconnections} constrain the mixing matrix to be doubly stochastic to keep training stable at scale, mHC-lite \citep{yang2026mhclitedontneed20} makes this constraint computationally cheaper to enforce, and Gated Residuals \citep{qwen2026qwen38next} keep multiple streams but drops the explicit mixing matrix, instead reading the streams with input-dependent elementwise gates. A second line of work keeps the outputs of all earlier layers and lets each layer read a learned combination of them, either with fixed per-layer weights, as in DenseFormer \citep{pagliardini2024denseformerenhancinginformationflow}, or with softmax attention over the outputs of earlier blocks, as in Attention Residuals \citep{team2026attention}. In both cases a layer is no longer limited to reading a single running sum, and all of these methods report quality gains over standard residual connections.

\begin{figure}[htp]
    \includegraphics[width=\linewidth]{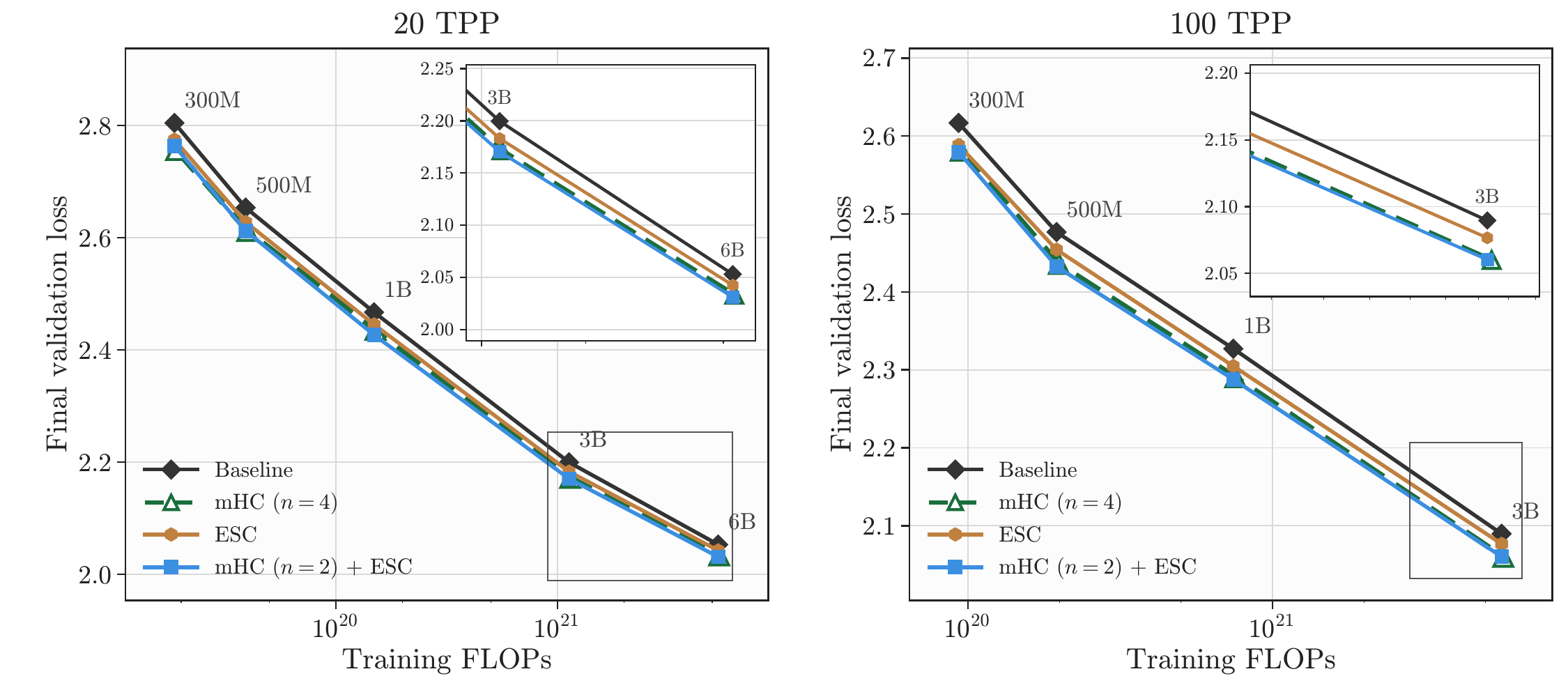}
    \caption{Final validation loss versus training FLOPs at 20 tokens per parameter (left, 300M to 6B parameters) and 100 tokens per parameter (right, 300M to 3B parameters). ESC improves over the baseline at every scale, and two-stream mHC with ESC matches four-stream mHC. Insets zoom in on the largest models.}
    \label{fig:esc_scaling}
\end{figure}

However, these gains do not come for free. With $n$ streams, every layer reads and writes an $n$-times wider residual state and, in a naive implementation, stores it for the backward pass, so the activation memory grows $n$-fold. Keeping the outputs of earlier layers similarly adds activation memory and memory traffic that grow with depth, and Gated Residuals add a controller with its own parameters and FLOPs. To keep this overhead small, the original papers pair each method with considerable infrastructure work, such as fused kernels, activation recomputation, and changes to pipeline-parallel communication. With this engineering in place, the reported overheads are small, but reproducing them requires custom kernels and changes to the training stack that go well beyond the architectural change itself. As a result, choosing among these methods in practice requires weighing not only their quality gains but also their speed and memory overhead, as well as the engineering effort needed to implement them efficiently.

In this work, we focus on mHC, Block AttnRes, and Gated Residuals, since each has been shown to be practical at scale: they have been used to train large models at DeepSeek \citep{xu2026deepseek}, Moonshot AI \citep{kimiteam2026kimik3}, and Qwen \citep{qwen2026qwen38next}, respectively. We compare them under a common setup, training dense models from 300M to 6B parameters and validating the comparison at longer data horizons. Alongside validation loss, we measure the training-time and memory overhead of each method and discuss the engineering each one requires. We find that all three methods improve over a standard residual stream across model sizes up to 6B parameters, but they differ in the kind of overhead they incur, for example memory traffic versus extra FLOPs, and in how invasive they are to implement.

We also observe that each of the original papers makes note of the method's learned use of the embedding stream \citep{zhu2025hyperconnections, team2026attention} or early layer information \citep{qwen2026qwen38next}. We therefore ask: How much performance can we recover by simply adding explicit per-layer access to the token embeddings? To address this, we study Embedding Skip Connections (ESC), which add the normalized token embedding to the residual stream before every layer through a single learned scalar per layer. ESC reuses the existing embedding, adds no new tables or streams, and can be implemented in a few lines of code, so its parameter, memory, and speed overheads are negligible.

On its own, ESC matches the baseline with about 11\% fewer training FLOPs, both for a 6B model at 20 tokens per parameter and for a 3B model at 100 tokens per parameter. It also composes with residual stream expansion: two-stream mHC with ESC matches four-stream mHC while almost halving the training-time overhead and reducing the memory overhead by 40\%. ESC likewise lets two-stream Gated Residuals match four-stream Gated Residuals, and at 100 tokens per parameter, Block AttnRes with ESC and half as many blocks matches or improves on its recommended configuration.

Re-injecting early information into deeper layers has been explored before. Closest to ESC are the modded-nanogpt \citep{jordan2024moddednanogpt} and nanochat \citep{karpathy2026nanochat} codebases, which add the normalized embedding back into the residual stream before every block through learned per-layer scalars. See \Cref{sec:related} for a  more detailed review. In this work, we evaluate ESC systematically at scale and alongside residual stream expansion, and we show that this recovers much of the benefit of residual stream expansion at lower computational cost.

Our contributions are as follows:
\begin{itemize}
    \item We compare mHC, Block AttnRes, and Gated Residuals under a common setup, scaling model size from 300M to 6B parameters at 20 tokens per parameter and from 300M to 3B parameters at 100 tokens per parameter, and scaling data from 100 to 500 tokens per parameter at 500M parameters.
    \item We discuss practical considerations for using these methods, including their training-time and memory overhead, the implementation and engineering effort they require, and their training stability.
    \item Motivated by observations in the original papers that these methods make substantial use of the token embedding or early-layer outputs, we study Embedding Skip Connections (ESC), which add the normalized token embedding to every layer through one learned scalar per layer. On its own, ESC matches the baseline with about 11\% fewer training FLOPs at negligible overhead.
    \item We show that ESC composes with residual stream expansion, matching the quality of larger configurations at lower computational cost, e.g., two-stream mHC with ESC matches four-stream mHC, two-stream Gated Residuals with ESC match four streams, and ESC lets Block AttnRes use half as many blocks at 100 tokens per parameter.
\end{itemize}

\section{Background and Related Work}
\label{sec:background}

\subsection{Residual Stream Methods}

\begin{table}[t]
\centering
\small
\begin{tabular}{lllll}
\toprule
Method & Params & Residual state & FLOPs & Knob \\
\midrule
Baseline
& ---
& $O(Td)$
& ---
& --- \\

Block AttnRes
& $O(Ld)$
& $O(NTd)$
& $O(LNTd)$
& $N$ \\

mHC (Sinkhorn)
& $O(Ln^3d)$
& $O(nTd)$
& $O(LT(n^3d+Kn^2))$
& $n,K$ \\

mHC-lite (permutations)
& $O(Lnd(n+n!))$
& $O(nTd)$
& $O(LTnd(n+n!))$
& $n$ \\

Gated Residual
& $O(Lnd(r+n))$
& $O(nTd)$
& $O(LTnd(r+n))$
& $n,r$ \\

Embedding skip conn.
& $O(L+d)$
& $O(Td)$
& $O(LTd)$
& --- \\
\bottomrule
\end{tabular}
\caption{
Additional parameters and FLOPs beyond the baseline transformer,
and total retained residual-state storage.
$L$ counts layers (each with an attention and an FFN sublayer), $T$ counts tokens, and $d$ is hidden width.
Block AttnRes retains $N$ block representations;
mHC and GR maintain $n$ streams.
$K$ is the Sinkhorn iteration count and $r$ the GR bottleneck rank.
The mHC-lite expressions assume $d \ge n$.
Each sublayer reads and writes the residual state, so per-sublayer
memory traffic scales with the residual-state column.
The constant factor, i.e., the number of passes over the residual state per sublayer,
depends on how the read, write, and mixing operations are fused, and for Block AttnRes
on whether reads of the stored blocks are batched across the sublayers of a block
(\Cref{app:train-overhead-opt}).
Each method except embedding skip connections has a configuration
parameter that trades off overhead against performance gain.
\citet{xie2026mhcmanifoldconstrainedhyperconnections}
use $n=4$ streams, \citet{team2026attention}
recommend approximately $N=8$ blocks, and
\citet{qwen2026qwen38next} use $n=4$ and $r=d/8$.
}
\label{tab:overhead}
\end{table}

Residual connections were introduced by \citet{he2015deepresiduallearningimage} for deep convolutional networks and adopted in the original transformer architecture \citep{vaswani2017attention}. Let $h^{(\ell)} \in \mathbb{R}^{d}$ denote the residual stream entering layer $\ell$ (one transformer block), initialized as $h^{(0)} = E_t$, the embedding of input token $t$. Each layer has two sublayers, $F^{(\ell)}_s$ with $s \in \{\mathrm{attn}, \mathrm{ffn}\}$, and each adds its output to the stream: in the standard residual formulation \citep{he2016identitymappings}, each sublayer updates $h \leftarrow h + F^{(\ell)}_s(h)$. Current practice inserts a normalization layer either on the sublayer input (pre-norm) or after the residual addition (post-norm): \[ h \leftarrow h + F^{(\ell)}_s\!\left(\mathrm{Norm}(h)\right) \qquad\text{vs.}\qquad h \leftarrow \mathrm{Norm}\!\left(h + F^{(\ell)}_s(h)\right). \] Pre-norm is standard in modern language models \citep{baevski2019adaptiveinputrepresentationsneural,xiong2020layernormalizationtransformerarchitecture}. We adopt pre-norm with RMSNorm \citep{zhang2019rootmeansquarelayer}: \[ h \leftarrow h + F^{(\ell)}_s\!\left(\mathrm{RMSNorm}(h)\right), \] with a final $\mathrm{RMSNorm}$ applied to $h^{(L)}$ before the unembedding.

The pre-norm residual stream provides an identity path from $h^{(0)}$ to the final layer, which stabilizes gradient flow and enables training at depth \citep{he2016identitymappings,xiong2020layernormalizationtransformerarchitecture}. However, a layer's access to earlier representations is mediated entirely by a single accumulated stream.

Attention Residuals (AttnRes) \citep{team2026attention} propose using input-dependent softmax weights over previous sublayer outputs. Each sublayer holds a learned pseudo-query and attends over the outputs of all previous sublayers together with the token embedding. Numbering the $2L$ sublayers in order as $F_1, \dots, F_{2L}$:

\[ v_0 = h^{(0)}, \qquad v_i = F_i\!\left(\mathrm{RMSNorm}(h_i)\right), \qquad k_i = \mathrm{RMSNorm}\!\left(v_i\right) \] \[ h_i = \sum_{j=0}^{i-1} \alpha_{j \to i} \, v_j, \qquad \alpha_{j \to i} = \frac{\exp\!\left(w_i^{\top} k_j\right)} {\sum_{m=0}^{i-1} \exp\!\left(w_i^{\top} k_m\right)} \]

where $h_i$ is the input to sublayer $i$ and $w_i$ is its learned pseudo-query. In practice, the authors recommend Block AttnRes, which partitions the layers into 
$N$ blocks, sums outputs within each block, and attends only over the completed block representations, the partial sum of the current block, and the token embedding, reducing memory and communication from 
$O(Ld)$ to $O(Nd)$.

Hyper-Connections (HC) \citep{zhu2025hyperconnections} instead take the approach of widening the stream itself, replacing $h^{(\ell)} \in \mathbb{R}^{d}$ with $n$ parallel streams and learning how information is mixed within them. Around each sublayer $F^{(\ell)}_s$, \[ x \leftarrow \mathcal{H}^{\mathrm{res}}_{\ell} x + \mathcal{H}^{\mathrm{post}\top}_{\ell} F^{(\ell)}_s\!\left(\mathcal{H}^{\mathrm{pre}}_{\ell} x\right), \] where $x \in \mathbb{R}^{n \times d}$, $\mathcal{H}^{\mathrm{res}}_{\ell} \in \mathbb{R}^{n \times n}$ mixes the streams, and $\mathcal{H}^{\mathrm{pre}}_{\ell}, \mathcal{H}^{\mathrm{post}}_{\ell} \in \mathbb{R}^{1 \times n}$ read from and write back to them. Each sublayer has its own coefficients; we omit $s$ from their subscripts for brevity. Unrolling the HC
recurrence shows that the read at each sublayer is also a weighted sum over earlier sublayer outputs, so HC acts as a linear recurrence over depth with an $n \times d$ state,
whereas AttnRes is its softmax counterpart that retains all (block) outputs \citep{team2026attention}. However, because $\mathcal{H}^{\mathrm{res}}_{\ell}$ is unconstrained, the composite mapping across layers loses the identity pathway and admits unbounded signal amplification or attenuation, potentially destabilizing large-scale training \citep{xie2026mhcmanifoldconstrainedhyperconnections}. 

Manifold-Constrained Hyper-Connections (mHC) \citep{xie2026mhcmanifoldconstrainedhyperconnections} address this by constraining $\mathcal{H}^{\mathrm{res}}_{\ell}$ to be doubly stochastic, so that stream mixing only redistributes signal across streams: products of doubly stochastic matrices remain doubly stochastic, so the sum over streams is preserved through depth and the composite residual mapping cannot amplify the signal. The read and write coefficients are likewise constrained to be non-negative, and all coefficients are predicted per token from the normalized streams. mHC enforces the constraint approximately with $K$ Sinkhorn iterations; mHC-lite \citep{yang2026mhclitedontneed20} instead parameterizes $\mathcal{H}^{\mathrm{res}}_{\ell} = \sum_k \mathrm{softmax}(\lambda_\ell)_k P_k$ as a convex combination of permutation matrices $P_k$, which is exactly doubly stochastic. We use mHC-lite in all experiments (\Cref{sec:survey}).

More recently, \citet{qwen2026qwen38next} introduce Gated Residuals (GR), which widen
the residual stream to $n$ streams $x = [h_{1}; \dots; h_{n}] \in \mathbb{R}^{n \times d}$
but drop the explicit stream-mixing matrix. Each sublayer reads an elementwise-gated
average of the normalized streams and writes its output back to every stream through a
scalar gate:
\begin{equation}
  \tilde x_\ell = \frac{1}{n}\sum_{i=1}^{n} g_{\ell,i} \odot \mathrm{RMSNorm}_i(h_{i}),
  \qquad
  h_{i} \leftarrow h_{i} + w_{\ell,i}\, F^{(\ell)}_s\!\left(\tilde x_\ell\right),
\end{equation}
where the read gates $g_{\ell,i} \in (0,1)^d$ and write gates $w_{\ell,i} \in (0,2)$ are
predicted per token from the normalized streams, the read gates through a rank-$r$
bottleneck:
\begin{equation}
  g_{\ell} = \sigma\!\left(W^{\uparrow}_\ell\, \mathrm{SiLU}\big(W^{\downarrow}_\ell \hat x_\ell / n\big)\right),
  \qquad
  w_{\ell} = 2\sigma\!\left(W^{w}_\ell \hat x_\ell / n\right),
\end{equation}
with $\hat x_\ell = \operatorname{vec}\big(\mathrm{RMSNorm}_i(h_{i})\big)_{i=1}^{n} \in \mathbb{R}^{nd}$
the concatenated normalized streams, $W^{\downarrow}_\ell \in \mathbb{R}^{r \times nd}$ and
$W^{\uparrow}_\ell \in \mathbb{R}^{nd \times r}$ the down- and up-projections of the bottleneck, and
$W^{w}_\ell \in \mathbb{R}^{n \times nd}$ the write-gate projection. The read gate
$g_\ell \in (0,1)^{nd}$ holds one gate per stream and channel, and $g_{\ell,i} \in (0,1)^d$
denotes the gates for stream $i$. Similar to HC, each sublayer has its own gates and
controller weights, and we omit $s$ from their subscripts. Because there is no stream-mixing matrix, each stream
keeps an identity path, and the streams interact only through the shared read and the
controller: each stream accumulates the same sublayer outputs with its own write gates,
so stream $i$ entering any sublayer is $h_{i} = h_{0,i} + \sum_{k} w_{k,i}\, y_k$, summing over
the outputs $y_k$ of all earlier sublayers $k$.

\subsection{Related Work}
\label{sec:related}

\paragraph{Extensions and simplifications of residual-stream methods.} Several recent works build on the methods we study, either extending their capacity or simplifying them while retaining their gains. xHC \citep{zhang2026xhc} enriches the MLP write with causal depthwise convolutions over neighboring tokens and mixes and writes to only $k$ active streams at each sublayer, in order to scale mHC beyond $n=4$ streams. Multi-Head Attention Residuals \citep{luo2026multi} split the AttnRes pseudo-query into $H$ heads, each with its own softmax over depth on a $d/H$-dimensional slice of the sources, so that different feature subspaces can read from different layers. SimpleHC \citep{zhang2026design} removes the stream-mixing matrix from mHC and computes the gates for groups of sublayers from a shared state, so the expanded residual state is read and written once per group. Single-Pass mHC \citep{xu2026deepseek} reads the residual streams in each block using mixing coefficients predicted by the previous block, removing a pass over the residual state with negligible loss in quality. Linear Depth Memory \citep{gonzalez2026depthmemory} instead keeps the standard residual stream and adds a fixed-size matrix memory that each layer reads from and writes to, a linear-attention counterpart to AttnRes updated with recursive least squares.

\paragraph{Comparisons of residual-stream methods.} Closest to our survey, DepthBench \citep{wang2026depthbench} compares ten architectures, including Hyper-Connections, mHC, and Full and Block AttnRes, across width--depth ratios at a fixed model size (mainly 400M, with checks up to 1.6B), and finds that Hyper-Connections and Full AttnRes, unlike Pre-LN, continue to improve at deep--narrow shapes. Their study asks whether these methods make use of additional depth; ours asks how their gains and computational costs change with scale at standard shapes. We scale models to 6B parameters rather than fixing their size, tune the learning rate for each method at each scale, include Gated Residuals, and measure the training and inference overhead of optimized implementations, which we fold into a wall-clock comparison.

\paragraph{Re-injecting early representations.} Several works give later layers direct access to early representations. DenseFormer \citep{pagliardini2024denseformerenhancinginformationflow} lets each block read a learned, fixed-weight average of all previous block outputs and the embedding; in our 100 TPP experiments it reaches a loss similar to ESC (\Cref{app:denseformer}). Value residual learning \citep{zhou2024valueresidual}, motivated by the observation that the standard residual stream fails to preserve token-level information in deeper layers, adds the first layer's attention values to those of every later layer; SATFormer \citep{gunasekaran2026satformer} controls this access with a context-dependent gate. Both add little computational cost. TIDE \citep{jaiswal2026tide} adds new embedding tables that a depth-conditioned router injects into every layer, adding 0.5--6B embedding parameters to a 1B model. Closest to ESC, the modded-nanogpt \citep{jordan2024moddednanogpt} and nanochat \citep{karpathy2026nanochat} codebases add the normalized embedding back into the residual stream before every block through learned per-layer scalars, together with a learned scalar on the stream itself. ESC differs from DenseFormer and value residuals in re-injecting the token embedding itself rather than intermediate activations, and from TIDE in reusing the existing embedding table rather than adding new ones. It uses only one scalar per layer, and we evaluate it systematically up to 6B parameters with measured overhead, and in combination with residual-stream expansion techniques.

\section{Comparison of residual stream methods}
\label{sec:survey}

\subsection{Experiment Setup}

We compare mHC, Block AttnRes, and Gated Residuals by training dense transformers from 300M to 3B parameters at both 20 and 100 tokens per parameter (TPP). To validate that the trends hold at larger scale and longer training, we also train 6B models at 20 TPP and 500M models for up to 500 TPP. For all model-scaling runs, we sweep the learning rate per method at each model size; for the data-scaling runs, we use a fixed learning rate of $3\times10^{-3}$. Full model details are provided in Appendix~\ref{appendix:model_details}. We report final validation loss below and additional metrics in Appendix~\ref{appendix:evals}.

\paragraph{Baseline} The baseline model uses a standard pre-norm residual stream: an RMSNorm precedes each attention and FFN sublayer, whose outputs are added back into a single unnormalized residual stream, and a final RMSNorm precedes the untied output head. 

\begin{figure}
    \centering
    \includegraphics[width=\linewidth]{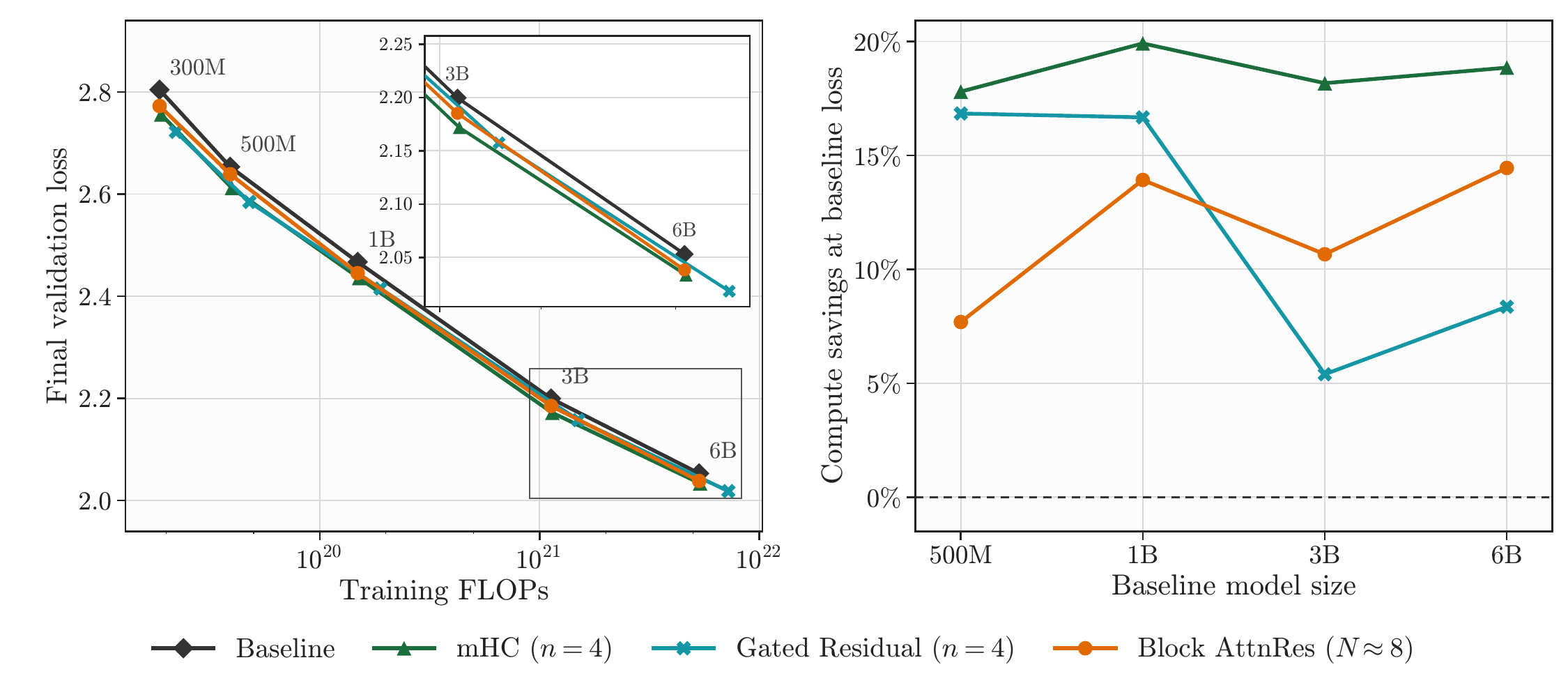}
    \caption{\textbf{Left:} Final validation loss versus training FLOPs for models from 300M to 6B parameters. Models are trained for 20 tokens per parameter. \textbf{Right:} Compute saved at matched loss, $1 - C_{\text{method}}/C_{\text{baseline}}$, where $C_{\text{method}}$ is the training compute at which the method reaches the baseline's final loss at each size (interpolated linearly in log FLOPs between adjacent model sizes).}
    \label{fig:scaling_survey}
\end{figure}

\paragraph{mHC} We use the mHC-lite parameterization \citep{yang2026mhclitedontneed20},
which makes the residual mixing matrix exactly doubly stochastic instead of
approximating it with Sinkhorn iterations. The residual stream is expanded into $n$
parallel streams $h_1, \dots, h_n$ ($n=4$ in the main experiments), and one connection module is applied around each
sublayer. At every sublayer the module reads a gated combination of the streams,
$h_{\mathrm{pre}} = \sum_i \sigma(a_i)\, h_i$; transports the streams by
$\mathcal{H}^{\mathrm{res}} = \sum_k \mathrm{softmax}(\lambda)_k P_k$, a convex
combination of permutation matrices $P_k$; and writes the sublayer output back into
stream $i$ with gate $2\sigma(b_i)$. All coefficients are input-conditional: a
zero-initialized linear projection of $\mathrm{RMSNorm}(h)$ produces per-token deltas
to $a$, $\lambda$ and $b$, so the controller contributes nothing at initialization.
The static biases are $a_i = \mathbf{1}[i \equiv m \bmod n]$, where $m = 2\ell$ for the attention and $m = 2\ell+1$ for the FFN sublayer of layer $\ell$, $b_i = 1$, and
$\lambda_k = 0$ for the identity permutation and $-8$ for all others, placing
$99.97\%$ ($n{=}2$) or $99.2\%$ ($n{=}4$) of the transport mass on the identity.

 \paragraph{AttnRes}
  For the main experiments, we use Block AttnRes with $N\approx 8$ blocks. Each attention and FFN sublayer, as well as the final readout, has its own depth query and RMSNorm gain. Queries are
  initialized to zero and RMSNorm gains to one, so all available block summaries receive uniform weight at initialization.  

\paragraph{Gated Residual}
Following \citet{qwen2026qwen38next}, we use $n=4$ streams, a separate GR module around
every attention and FFN sublayer, per-stream RMSNorm gains, per-token elementwise
read gates through a rank-$r=d/8$ bottleneck, and per-stream scalar write gates, with
no stream-mixing matrix. The gated read is the sublayer input, replacing the block's
pre-normalization, and a final GR read replaces the RMSNorm before the output head.
The streams are initialized as $n$ copies of the token embedding, and the controller
weights use standard random initialization.

\subsection{Results}

\paragraph{\textbf{Model Size Scaling}} At 20 TPP, mHC, Block AttnRes, and Gated Residuals all improve over the baseline at every model size up to 6B parameters (Figure~\ref{fig:scaling_survey}). We then measure compute efficiency at each model size by finding how much training compute each method would use to match the baseline's final validation loss: we interpolate each method's validation loss linearly in log training FLOPs between adjacent model sizes and report savings as $1 - C_{\text{method}} / C_\text{baseline}$, where $C_{\text{method}}$ is the compute at which the method reaches the baseline's loss (Figure~\ref{fig:scaling_survey}, right). We find that mHC offers the most consistent compute efficiency, saving 18--20\% of training compute at every scale (18.9\% at 6B). Block AttnRes saves less at small scale but tends to improve with size, from 7.7\% at 500M to 14.4\% at 6B, although the trend is not monotonic.  Gated Residual is nearly as efficient as mHC at 500M and 1B (17\%), but its savings drop to 5--8\% at 3B and 6B.  We note that compute efficiency is a less favorable metric for Gated Residual: its overhead includes additional FLOPs from its controller, whereas the overhead of mHC and Block AttnRes comes mostly from memory traffic. We compare measured wall-clock overhead in Section~\ref{sec:discussion_results}.

\paragraph{\textbf{Data Scaling}}  At a fixed 500M model size, extending training from 100 to 500 TPP leaves each method's gain over the baseline largely unchanged (Appendix~\ref{app:data_scaling}; all runs use a fixed peak learning rate of $3\times10^{-3}$, so we use them to compare trends across horizons rather than methods). We also include model scaling results at 100 TPP, from 300M to 3B parameters, in \Cref{fig:tpp100-data-scaling}. 

\subsection{Discussion of Results}
\label{sec:discussion_results}

 \paragraph{Training and inference overhead} Even when final validation loss across methods looks similar, each method offers its own trade off between FLOP overhead, memory traffic and activation overhead, and ease of implementation. We implement the optimizations recommended by the authors for each method and compare train time and memory overhead. However our implementations may leave room for further optimization and overhead may change with model configuration, scale, and parallelism strategies; \emph{we intend our discussion to be a reference for overhead considerations rather than a ground-truth quantitative comparison.} In particular, we do not use pipeline parallelism, and we use dense rather than mixture-of-experts (MoE) models \citep{shazeer2017outrageously,fedus2022switch}. Most published overhead numbers come from large MoE models, e.g.\ 6.7\% training overhead for mHC on a 27B MoE \citep{xie2026mhcmanifoldconstrainedhyperconnections} and $<2\%$ inference overhead for Block AttnRes on a 48B-total, 3B-active MoE \citep{team2026attention}. The computational cost of residual-stream operations scales with the residual width $d$ and depth rather than with total capacity, and MoE models grow capacity through experts without widening $d$, so these operations make up a smaller share of their step time, which is further dominated by expert routing and communication \citep{qiu2026gatednorm}. Our dense models therefore provide a complementary data point on overhead: for Block AttnRes, for example, we measure 4--7\% inference overhead at 30B parameters (\Cref{app:overhead}). 

\begin{figure}[t]
    \centering
    \includegraphics[width=\linewidth]{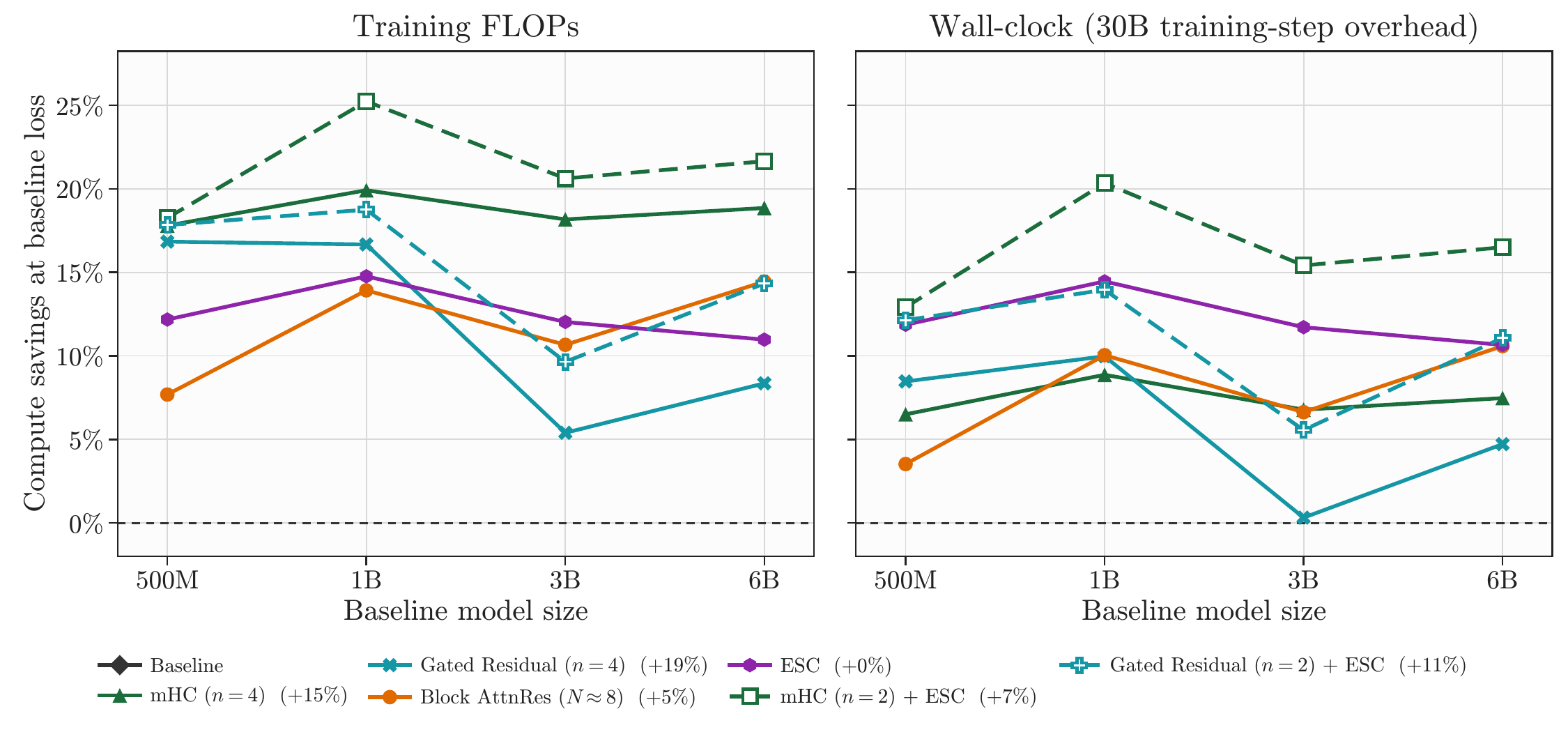}
    \caption{Compute savings at the baseline's final loss at 20 tokens per parameter, measured in training FLOPs (left) and in wall-clock time using each method's measured training-step overhead at 30B (right; overheads in the legend and \Cref{tab:train-overhead-scale}).}
    \label{fig:overhead-adjusted-savings}
\end{figure}

We analyze computational cost both via FLOPs and wall-time overhead, as the primary overhead from mHC and Block AttnRes comes from increased memory-traffic rather than additional FLOPs. We measure the training step time and peak memory of each
method at 6B, 11B, and 30B parameters, as well as inference latency at 6B and 30B, using the fastest implementation we found for each method
(\Cref{app:train-overhead,app:overhead}). At 30B, mHC ($n{=}4$) adds 15\% to the
training step time and 38\% to peak memory, Gated Residual ($n{=}4$) about 19\% and 89\%, and
Block AttnRes ($N{\approx}8$) 4.5\% and 9\%. Block AttnRes also has the lowest inference overhead.
Accounting for these overheads reduces the savings in
\Cref{fig:scaling_survey}: for the 6B models, the compute savings of mHC fall from 19\% in
training FLOPs to about 7.5\% in wall-clock time, those of Block AttnRes from 14\%
to about 11\%, and those of Gated Residual from 8\% to about 5\%, with almost no
savings at 3B (\Cref{fig:overhead-adjusted-savings}).

\begin{figure}[h]
    \centering
    \includegraphics[width=0.7\linewidth]{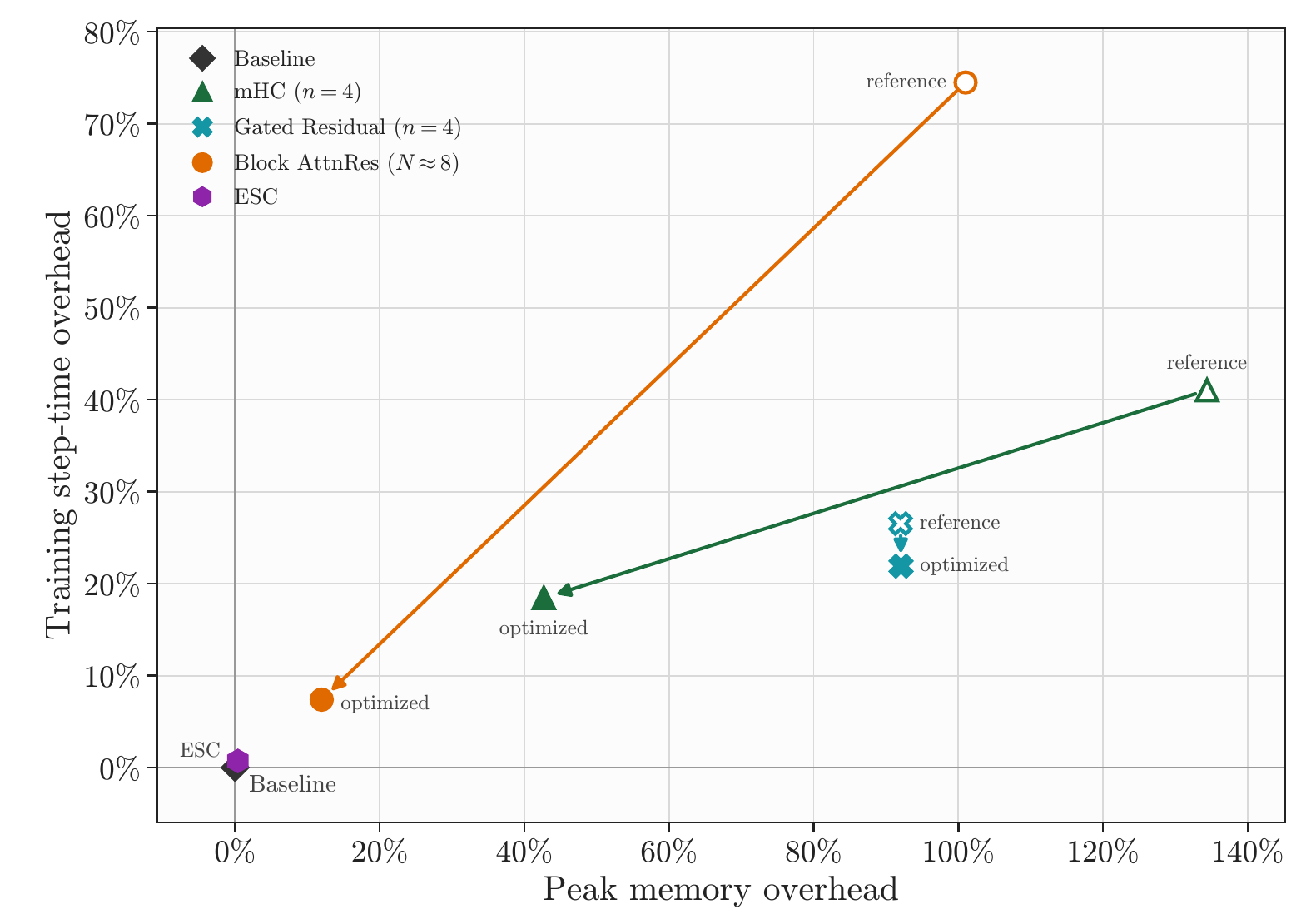}
    \caption{Training step-time and peak-memory overhead at 6B relative to the baseline, for the reference implementation (hollow markers) and the fastest implementation (filled markers) of each base method; the ESC variants are listed in \Cref{tab:train-overhead}. Arrows show the effect of the optimizations described in \Cref{app:train-overhead-opt}.}
    \label{fig:train-overhead-ref-opt}
\end{figure}

The three methods differ in where their overhead comes from and in how much
engineering it takes to reduce it (\Cref{fig:train-overhead-ref-opt}). Block AttnRes is the computationally cheapest once optimized,
but only after substantial work: a plain PyTorch implementation at 6B adds 74\% to the
step time, and reaching 7\% requires the two-phase computation of
\citet{team2026attention} including changes to how the attention is batched and compiled. mHC's
computational cost is dominated by memory traffic over the $n$-stream state and 
additional small kernels per sublayer; fused kernels for coefficient prediction and stream mixing reduce its overhead from $41\%$ to $18\%$. Gated Residual is the simplest to implement, and a
straightforward PyTorch implementation is already close to our fastest (27\%
versus 22\%). Most of its step-time overhead is extra computation rather than
memory traffic: its low-rank controller adds 17\% to the baseline's parameters
and about 15\% to the FLOPs per token at 6B, and this overhead persists at
larger scale since the controller rank grows with $d$. 

For the multi-stream methods, memory can be the bigger concern: keeping the
$n$-stream residual state of every layer for the backward pass adds 38--89\% to
peak memory at 30B. In memory-constrained settings this can force activation
recomputation or smaller per-device batches, which in turn adds time.

\paragraph{Learning-rate sensitivity}
At 20 TPP, we found that tuning each method's learning rate separately was important: the best peak learning rate for mHC, Block AttnRes, and Gated Residual tends to be 2--3$\times$ lower than the baseline's (\Cref{tab:lr-sweeps}). Trained at the baseline's optimal learning rate, mHC and Block AttnRes lose much of their performance gain, while Gated Residual is less sensitive, keeping about half of its improvement (\Cref{fig:lr-sensitivity}). 
At 3B, mHC performs worse than the baseline at the baseline's optimal learning rate (2.255 vs.\ 2.200). At 6B, mHC performs worse even at one-third of the baseline's optimal learning rate (2.097 vs.\ 2.053). This reflects mHC's greater sensitivity to higher learning rates: at both scales, moving one sweep step above the optimal learning rate increases final loss by 0.06--0.08 for mHC, compared with about 0.02 for the other methods.
\citet{wang2026depthbench} similarly observe that unconstrained Hyper-Connections become less stable at larger scales and may require finer learning-rate tuning. At 100 TPP the shift in optimal learning rate largely disappears: the methods' optima are similar to the baseline's, and each method improves on the baseline when trained at the baseline's learning rate.

\section{Embedding Skip Connections}

While mHC, AttnRes and GR all offer consistent performance gains over the baseline, they each come with nontrivial training-time and memory overhead and require engineering to keep these computational costs manageable. In this section, we explore how much performance can be recovered from simple per-layer access to the embedding stream, motivated by the observation that for every residual stream method we surveyed, the authors highlight the prominent use of the embedding stream or first layer output in the patterns the method learns. 

First, we measure the performance gains by adding an explicit embedding skip connection into each layer. Embedding skip connections store the normalized post-embedding state $e \triangleq \operatorname{RMSNorm}_{E}(u)$, where $u = E_t$ and the shortcut normalization is shared across all layers, and add it to the residual stream before every layer after the first through a learned scalar $\alpha_\ell$. Starting from $h^{(0)}=\alpha_0 u$, layer $0$ applies its usual attention and FFN updates without adding the normalized shortcut. Each subsequent layer $\ell=1,\ldots,L-1$ computes \begin{align} \tilde h^{(\ell)} &= h^{(\ell)} + \alpha_\ell\, e, \\ h^{(\ell)}_{\mathrm{attn}} &= \tilde h^{(\ell)} + F^{(\ell)}_{\mathrm{attn}}\!\Big( \operatorname{RMSNorm}\big(\tilde h^{(\ell)}\big) \Big), \\ h^{(\ell+1)} &= h^{(\ell)}_{\mathrm{attn}} + F^{(\ell)}_{\mathrm{ffn}}\!\Big( \operatorname{RMSNorm}\big(h^{(\ell)}_{\mathrm{attn}}\big) \Big), \end{align} so the added embedding is carried forward in the residual stream and reaches both sublayers of every later layer. We initialize $\alpha_\ell=1$ for $\ell=0,\ldots,L-1$. ESC adds $L$ learned scalars, including the initial embedding scale $\alpha_0$, and one shared embedding normalization. The embedding skip connection (ESC) adds negligible overhead in training time and memory, and requires neither custom kernel engineering nor invasive architectural changes: it can be implemented in a few lines of standard framework code. 

We train a range of model sizes at both 20 and 100 TPP data horizons, up to 6B parameters at 20 TPP and up to 3B parameters at 100 TPP. 

We find that the embedding skip connection offers a consistent performance improvement through the largest model scale at each data horizon: ESC matches baseline performance with approximately $11\%$ fewer training FLOPs for both the 6B model at 20 TPP and the 3B model at 100 TPP. The final validation loss for each model scale is shown in \Cref{fig:esc_scaling}.

\begin{figure}[t]
    \centering
    \includegraphics[width=\linewidth]{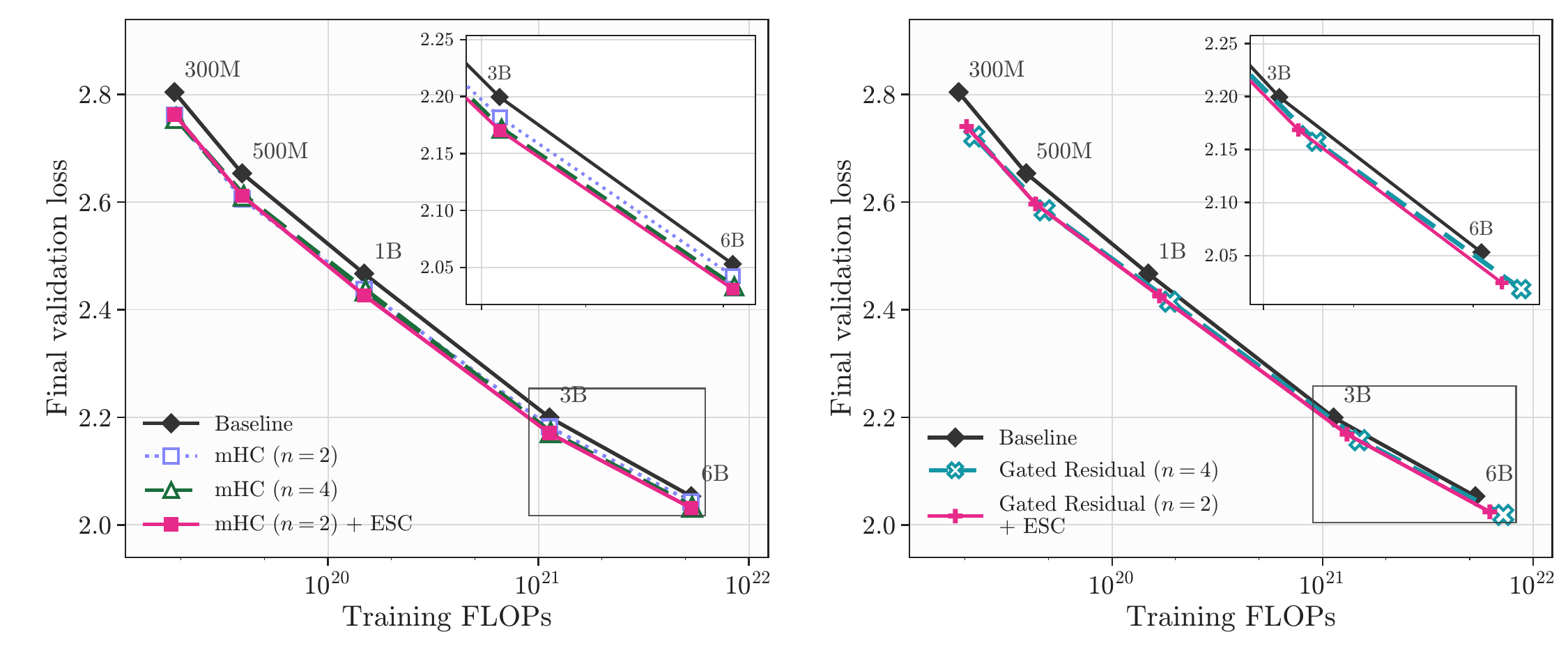}
    \caption{\textbf{Adding the embedding to a two-stream residual matches four streams.} Final validation loss versus training FLOPs at 20 tokens per parameter, for models from 300M to 6B parameters. \textbf{Left:} mHC with $n=2$ streams plus embedding shortcuts (ESC) matches mHC with $n=4$ from 500M parameters upward, closing the gap left by plain $n=2$. \textbf{Right:} Gated Residual with $n=2$ streams plus ESC reaches Gated Residual with $n=4$ at matched compute, despite keeping fewer learned streams.}
    \label{fig:combined_esc}
\end{figure}

Since ESC is nearly free, we next ask whether it can replace part of the capacity the other methods add. Below, we explore the use of explicit embedding access in composition with mHC, GR, and Block AttnRes.

\subsection{mHC with Embedding Shortcuts} We combine embedding shortcuts with mHC to provide direct access to the token representation separately from widening the residual stream. Let $X_\ell \in \mathbb{R}^{n \times d}$ be the $n$-stream state entering layer $\ell$, and let each layer carry per-stream gates $\boldsymbol{\alpha}_\ell \in \mathbb{R}^{n}$. Writing $\mathcal{M}_{\ell,s}$ for the mHC update of sublayer $s \in \{\mathrm{attn},\mathrm{ffn}\}$ (\Cref{sec:background}), the layer is \begin{equation} X_{\ell+1} = \mathcal{M}_{\ell,\mathrm{ffn}} \circ \mathcal{M}_{\ell,\mathrm{attn}} \big( X_\ell + \boldsymbol{\alpha}_\ell e^\top \big), \qquad X_0 = \boldsymbol{\alpha}_0 u^\top , \end{equation} for $\ell \ge 1$, with $u = E_t$ and $e = \operatorname{RMSNorm}_{E}(u)$ shared across layers. Layer $0$ applies its attention and
FFN updates directly to $X_0$. The shortcut is injected once per layer, ahead of the attention transport, so it conditions both the mHC controller and the persistent stream state. Initializing $\alpha_{\ell,i} = 1$, the two-stream model adds $2L$ scalar gates and one shared normalization. As shown in Figure~\ref{fig:combined_esc}, two-stream mHC with embedding shortcuts matches four-stream mHC at the overhead of a two-stream residual state: in our 30B benchmark it adds $7\%$ to the training step time and $23\%$ to peak memory, versus $15\%$ and $38\%$ for four streams.

\subsection{Gated Residuals with Embedding Shortcuts}

Similar to mHC, we combine the explicit embedding shortcut with GR to reduce the
number of streams without sacrificing performance. We use the same shortcut as for
mHC: the normalized embedding is written into every residual stream before each
layer, with a learned scalar per layer and stream.

Let $u = E_t$ and $e = \operatorname{RMSNorm}_E(u)$, with the embedding
normalization shared across layers. The $n$ streams are initialized as scaled
copies of the embedding, $h_i^{(0)} = \alpha_{0,i}\, u$, and before every layer
$\ell \ge 1$ the shortcut is added to each stream,
\begin{equation}
  h_i \leftarrow h_i + \alpha_{\ell,i}\, e, \qquad i = 1, \dots, n,
\end{equation}
after which the layer's attention and FFN sublayers apply the usual GR read and write,
\begin{equation}
  \tilde x_\ell = \frac{1}{n}\sum_{i=1}^{n} g_{\ell,i} \odot \operatorname{RMSNorm}_i(h_i),
  \qquad
  h_i \leftarrow h_i + w_{\ell,i}\, F^{(\ell)}_s\!\left(\tilde x_\ell\right),
\end{equation}
with read gates $g_{\ell,i}$ and write gates $w_{\ell,i}$ as in \Cref{sec:background};
as there, we omit the sublayer index $s$ on the gates.
The $\alpha_{\ell,i}$ are learned scalars, one per layer and stream, initialized to
$1$; the shortcut is added once per layer and so is shared by its attention and FFN
sublayers. Because GR streams are never mixed or decayed, after the shortcut at layer
$\ell$ stream $i$ holds $\alpha_{0,i} u + \big(\sum_{j=1}^{\ell} \alpha_{j,i}\big) e$ plus its
gated sublayer writes, so each stream carries its own learned, depth-dependent
amount of the embedding.

Adding ESC to GR adds $nL$ scalars and one shared embedding normalization. The
read and write pattern is unchanged, so with $n=2$ each sublayer still reads and
writes two $d$-vectors, against four and four for four-stream GR. As shown in
Figure~\ref{fig:combined_esc}, at matched compute two-stream GR with ESC matches or improves on 
four-stream GR at every scale from 500M parameters, while keeping a two-stream residual state.

\subsection{Attention Residuals with Embedding Shortcuts}

We combine Block AttnRes with embedding shortcuts and test whether explicit embedding shortcuts allows coarser application of the depth attention modules.

Let $u=E_t$ and $e=\operatorname{RMSNorm}_E(u)$, with the embedding
normalization shared across layers. We introduce one learned scalar
$\alpha_\ell$ per layer and define the cumulative shortcut coefficient
$c_\ell=\sum_{j=1}^{\ell}\alpha_j$, with $c_0=0$.
Writing $r_{\ell,s}$ for the Block AttnRes read entering sublayer
$s\in\{\mathrm{attn},\mathrm{ffn}\}$, its output becomes
\begin{equation}
    z_{\ell,s}
    = F_{\ell,s}\!\left(
        \operatorname{RMSNorm}_{\ell,s}
        \left(r_{\ell,s}+c_\ell e\right)
      \right).
\end{equation}

\begin{wrapfigure}{r}{0.45\textwidth}
    \vspace{-\baselineskip}
    \centering
    \includegraphics[width=\linewidth]{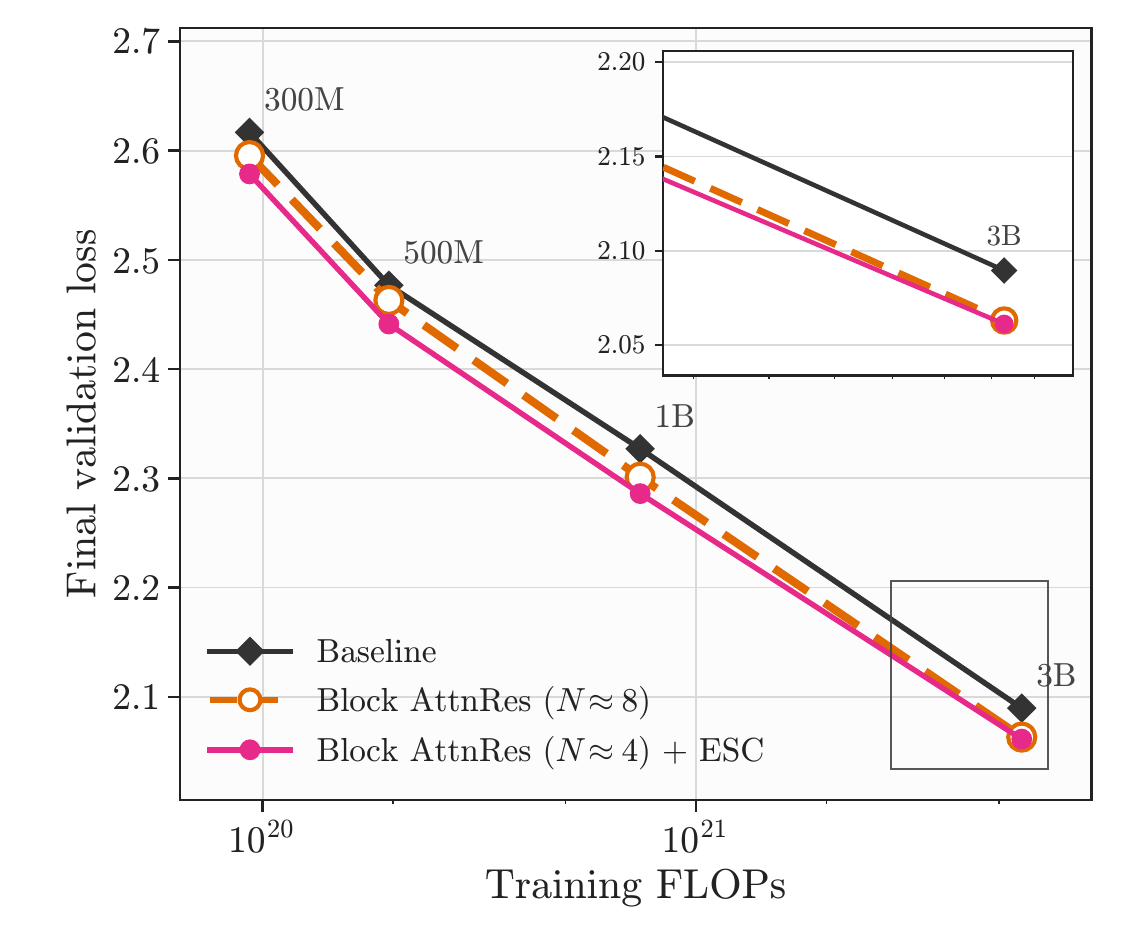}
    \caption{\textbf{Embedding shortcuts let coarser Block AttnRes match finer blocks.} Final validation loss versus training FLOPs at 100 tokens per parameter, for models from 300M to 3B parameters. Block AttnRes with $N\approx4$ blocks plus embedding shortcuts (ESC) matches or improves on Block AttnRes with $N\approx8$ blocks at every scale while keeping half as many block summaries.}
    \label{fig:attn_res_emb}
    \vspace{-\baselineskip}
\end{wrapfigure}
The cumulative coefficient is updated once per layer and shared by its
attention and FFN reads. The shortcut is added after depth routing and
before sublayer normalization; block summaries accumulate only the
sublayer outputs $z_{\ell,s}$, without an explicit shortcut write.
The initial embedding remains in routed history as $b_0=\alpha_0u$,
and the final depth read receives the shortcut $c_{L-1}e$ before output
normalization. Adding ESC adds $L$ scalar gates
and one shared embedding normalization. 

For Block AttnRes we report ESC results at 100 tokens per parameter (Figure~\ref{fig:attn_res_emb}). At 20 TPP, Block AttnRes with $N\approx4$ nearly matches $N\approx8$ at every scale, and we did not find that adding ESC improved Block AttnRes at that budget.  We initialize all ESC scales to 1, except for the 3B parameter model, where initializing all scales to 1 degraded training and we instead use a smaller initial scale (0.65). Whether the gain persists at larger scale, and if it narrows, whether a more robust initialization scheme could recover it, requires further validation.

\subsection{Compute efficiency with ESC variants}

\Cref{fig:overhead-adjusted-savings} compares the compute savings of each method at 20 TPP, measured in training FLOPs (left) and in wall-clock time (right), where each method's training compute is scaled by its measured training-step overhead at 30B (\Cref{tab:train-overhead-scale})\footnote{Gated Residual ($n{=}4$) runs out of memory at 30B in our configuration, so we use an estimated overhead (\Cref{tab:train-overhead-scale}).}. In training FLOPs, two-stream mHC with ESC saves the most of any method at every scale (18--25\%, versus 18--20\% for four-stream mHC), and two-stream Gated Residual with ESC exceeds four-stream Gated Residual at every scale (10--19\% versus 5--17\%).

When accounting for per-step time overhead, ESC keeps nearly all of its savings (11--15\%), while four-stream mHC falls to 7--9\% and four-stream Gated Residual to at most 10\%, with essentially none at 3B. Reducing the number of streams with ESC recovers much of this loss for mHC: two-stream mHC with ESC adds $+7\%$ to the step time rather than $+15\%$, so it saves 13--20\% of wall-clock time relative to the baseline (\Cref{fig:overhead-adjusted-savings}, right), about twice as much as four-stream mHC. For Gated Residual, two streams with ESC add $+11\%$ to the step time rather than about $+19\%$, and save 6--14\% of wall-clock time, against at most 10\% for four streams. Overall, two-stream mHC with ESC gives the largest wall-clock savings; ESC alone saves 11--15\%, similar to two-stream Gated Residual with ESC.

Block AttnRes with ESC is not included in \Cref{fig:overhead-adjusted-savings}, since we find it benefits from ESC only at 100 TPP. There, Block AttnRes with $N\approx4$ blocks and ESC matches or improves on $N\approx8$ at every scale (\Cref{fig:attn_res_emb}) at a slightly lower overhead ($+3.5\%$ step time and $+8\%$ memory at 30B, versus $+4.5\%$ and $+9\%$; \Cref{tab:train-overhead-scale}).

\section{Conclusion}

In this paper, we compare three recent residual stream expansion methods, mHC, Block AttnRes, and Gated Residuals, under a common setup, scaling model size from 300M to 6B parameters and data from 100 to 500 tokens per parameter. All three improve on a standard residual stream across these settings, but their training-time and engineering overhead must be taken into account. We hope this comparison serves as a practical reference for weighing quality gains against speed, memory, and implementation cost.

Motivated by the observations in the original papers that these methods make substantial use of the token embedding, we study Embedding Skip Connections (ESC), which add the normalized token embedding to every layer through one learned scalar per layer. ESC takes a few lines of code, adds negligible overhead, and on its own matches the baseline with about 11\% fewer training FLOPs. It also composes with existing residual stream expansion methods: for example, two-stream mHC with ESC matches four-stream mHC at lower training-time and memory overhead. ESC thus offers a simple and computationally cheap way to recover much of the benefit of residual stream expansion.

\clearpage
\newpage
\bibliographystyle{assets/plainnat}
\bibliography{paper}

\clearpage
\newpage
\beginappendix

\section{Model architecture details}
\label{appendix:model_details}

We include model details in Table~\ref{tab:v61_arch_ladder}. All models use $d_{\mathrm{head}}=128$, $\mathrm{ffn\_dim\_multiplier}=4$, $\mathrm{ffn\_exp}=1$, $\mathrm{multiple\_of}=256$, and max sequence length 8192. The models are pre-norm, and weights are truncated-normal with $\sigma = d^{-1/2}$ ($h^{-1/2}$ for the FFN down-projection), scaled by $1/\sqrt{2(\ell+1)}$ at layer $\ell$. All models use the Llama-3 tiktoken tokenizer with a vocabulary of 128,256 tokens; input and output embeddings are untied. For Block AttnRes we list the exact block configurations for the $N \approx 8$ and $N \approx 4$ settings in Table~\ref{tab:attnres-configs}.

\begin{table}[h]
\centering
\begin{tabular}{lrrrrrrr}
\hline
Scale & Params & Non-embed & $d$ & FFN width & Layers & Q heads & KV heads \\
\hline
300M & 338.2M & 174M  & 1280 & 3584 & 10 & 10 & 1 \\
500M & 490M   & 293M  & 1536 & 4096 & 12 & 12 & 2 \\
1B   & 967.7M & 705M  & 2048 & 5632 & 16 & 16 & 2 \\
3B   & 2.73B  & 2.34B & 3072 & 8192 & 24 & 24 & 4 \\
6B   & 6.06B  & 5.54B & 4096 & 11008 & 32 & 32 & 4 \\
\hline
\end{tabular}
\caption{Baseline model architecture ladder used for the residual-stream experiments. All entries use $d_{\mathrm{head}}=128$, max sequence length 8192, and a SwiGLU FFN of width $\mathrm{round\_up}(\tfrac{8}{3}d,\,256)$. Params counts all parameters except the input embedding; Non-embed excludes the output head as well.}
\label{tab:v61_arch_ladder}
\end{table}

\begin{table}[h]
\centering
\begin{tabular}{lrr|rr|rr}
\hline
 & & & \multicolumn{2}{c|}{$N\approx8$} & \multicolumn{2}{c}{$N\approx4$} \\
Model & Layers $L$ & Sublayers $2L$ & $S$ & $N$ & $S$ & $N$ \\
\hline
300M & 10 & 20 & 2 & 10 & 6  & 4 \\
500M & 12 & 24 & 4 & 6  & 6  & 4 \\
1B   & 16 & 32 & 4 & 8  & 8  & 4 \\
3B   & 24 & 48 & 6 & 8  & 12 & 4 \\
6B   & 32 & 64 & 8 & 8  & -- & -- \\
\hline
\end{tabular}
\caption{Block AttnRes configurations. $S$ is the block size in sublayers
(attention and MLP count separately) and $N = \lceil 2L/S \rceil$ the number of
blocks; the last block is partial when $S$ does not divide $2L$ (300M,
$N\approx4$: blocks of 6, 6, 6 and 2 sublayers). $S$ is kept even so blocks end
on layer boundaries, which rules out $N=8$ at 300M (nearest: 10 or 5) and
500M (nearest: 6 or 12).}
\label{tab:attnres-configs}
\end{table}

\section{Training details}

We tune the peak learning rate separately for the baseline, mHC, Block AttnRes, and Gated Residual at each model size, sweeping a subset of $\{10^{-4}, 3\times10^{-4}, 10^{-3}, 3\times10^{-3}, 6\times10^{-3}, 10^{-2}, 3\times10^{-2}\}$ until the best learning rate is bracketed; at 100 TPP a few optima remain at the edge of the sweep (Table~\ref{tab:lr-sweeps}). The ESC variants are tuned with smaller sweeps, so their optimum is not always bracketed.

\begin{table}[h]
\centering
\caption{\textbf{Learning-rate sweeps.} Peak learning rates tried for each method and model size (in units of $10^{-3}$). Each sweep covers only the subset of learning rates needed to locate the optimum, so the values tried differ across cells; ESC variants use smaller sweeps. \textbf{Bold}: lowest final validation loss (the run reported in the main text). $^{\times}$: diverged or finished more than 0.1 above the best. $^{\dagger}$: best learning rate at the edge of the sweep (lowest or highest tried, or the only one), so the optimum may lie further out. At 3B, Block AttnRes ($N\approx4$) + ESC initializes ESC scales after the first layer to 0.65.}
\label{tab:lr-sweeps}
\small
\resizebox{\linewidth}{!}{%
\begin{tabular}{lccccc}
\toprule
Method & 300M & 500M & 1B & 3B & 6B \\
\midrule
\multicolumn{6}{l}{\textit{20 tokens per parameter}} \\
\midrule
Baseline & 3, 6, \textbf{10}, 30$^{\times}$ & 3, \textbf{6}, 10 & 1, 3, 6, \textbf{10}, 30$^{\times}$ & 1, \textbf{3}, 6 & 1, \textbf{3}, 6 \\
ESC & 3, 6, \textbf{10}, 30$^{\times}$ & 3, 6, \textbf{10}, 30$^{\times}$ & 3, \textbf{6}, 10 & 1, \textbf{3}, 6 & 1, \textbf{3}, 6 \\
mHC ($n=2$) & 1, \textbf{3}, 6, 10$^{\times}$ & 1, \textbf{3}, 6 & \textbf{1}$^{\dagger}$, 3, 6, 10 & 0.3, \textbf{1}, 3 & \textbf{1}$^{\dagger}$, 3$^{\times}$ \\
mHC ($n=4$) & 1, \textbf{3}, 6, 10 & 1, \textbf{3}, 6 & 1, \textbf{3}, 6, 10$^{\times}$ & 0.3, \textbf{1}, 3 & 0.1, \textbf{0.3}, 1 \\
mHC ($n=2$) + ESC & 1, \textbf{3}, 6, 10 & 3, \textbf{6}, 10$^{\times}$ & 1, \textbf{3}, 6, 10 & 1, \textbf{3}, 6 & 1, \textbf{3}$^{\dagger}$ \\
Gated Residual ($n=4$) & 1, 3, \textbf{6}, 10 & 1, 3, \textbf{6}, 10 & 1, \textbf{3}, 6 & 0.3, \textbf{1}, 3, 6 & 0.3, \textbf{1}, 3 \\
Gated Residual ($n=2$) & 1, \textbf{3}, 6, 10 & 3, \textbf{6}, 10 & 1, \textbf{3}, 6 & 0.3, \textbf{1}, 3 & -- \\
Gated Residual ($n=2$) + ESC & 1, \textbf{3}, 6, 10 & \textbf{3}$^{\dagger}$, 6, 10 & 1, \textbf{3}, 6 & \textbf{1}$^{\dagger}$, 3 & \textbf{1}$^{\dagger}$ \\
Block AttnRes ($N\approx8$) & 1, \textbf{3}, 6, 10$^{\times}$ & 1, \textbf{3}, 6 & 1, \textbf{3}, 6, 10$^{\times}$ & 0.3, \textbf{1}, 3 & 0.3, \textbf{1}, 3 \\
Block AttnRes ($N\approx4$) & 3, \textbf{6}, 10$^{\times}$ & 1, \textbf{3}, 6 & 1, \textbf{3}, 6, 10$^{\times}$ & 0.3, \textbf{1}, 3 & -- \\
\midrule
\multicolumn{6}{l}{\textit{100 tokens per parameter}} \\
\midrule
Baseline & 1, \textbf{3}, 6, 10 & 3, \textbf{6}, 10 & 1, \textbf{3}, 6, 10 & 0.3, \textbf{1}, 3 & -- \\
ESC & 3, 6, \textbf{10}$^{\dagger}$ & 3, \textbf{6}, 10, 30$^{\times}$ & 1, \textbf{3}, 6 & 1, \textbf{3}$^{\dagger}$ & -- \\
mHC ($n=2$) & 6, \textbf{10}$^{\dagger}$ & 1, \textbf{3}, 6, 10 & 1, \textbf{3}, 6 & \textbf{1}$^{\dagger}$, 3 & -- \\
mHC ($n=4$) & 3, 6, \textbf{10}$^{\dagger}$ & 3, \textbf{6}, 10 & \textbf{1}$^{\dagger}$, 3, 6 & 0.3, \textbf{1}, 3 & -- \\
mHC ($n=2$) + ESC & 1, \textbf{3}, 6, 10 & 1, \textbf{3}, 6, 10 & 1, \textbf{3}, 6 & 0.3, \textbf{1}, 3 & -- \\
Gated Residual ($n=4$) & \textbf{3}$^{\dagger}$, 6, 10 & \textbf{3}$^{\dagger}$, 6, 10 & 0.3, \textbf{1}, 3, 6 & 0.3, 1, 3, \textbf{6}$^{\dagger}$ & -- \\
Gated Residual ($n=2$) & -- & 1, 3, \textbf{6}$^{\dagger}$ & 0.3, \textbf{1}, 3, 6 & 1, \textbf{3}, 6 & -- \\
Gated Residual ($n=2$) + ESC & -- & \textbf{6}$^{\dagger}$, 10 & 1, \textbf{3}, 6 & 1, \textbf{3}, 6 & -- \\
Block AttnRes ($N\approx8$) & 3, \textbf{10}$^{\dagger}$ & 3, \textbf{6}, 10 & 1, \textbf{3}, 6 & 1, \textbf{3}, 6 & -- \\
Block AttnRes ($N\approx4$) & 1, 3, \textbf{6}$^{\dagger}$ & 1, \textbf{3}, 6 & 1, 3, \textbf{6}, 10 & 1, \textbf{3}, 6 & -- \\
Block AttnRes ($N\approx4$) + ESC & 3, \textbf{6}, 10 & 3, \textbf{6}, 10 & \textbf{3}$^{\dagger}$ & \textbf{3}$^{\dagger}$ & -- \\
\bottomrule
\end{tabular}}
\end{table}

All runs use AdamW ($\beta_1=0.9$, $\beta_2=0.95$, $\epsilon=10^{-8}$, gradient-norm clipping at 1.0) with a linear warmup over the first $10\%$ of steps followed by a cosine decay to $3\times10^{-10}$, and a weight decay set per run from the step count, $\lambda = 1/(\tau N_{\mathrm{steps}})$ with $\tau=0.0732$.

\begin{table}[h]
\centering
\begin{tabular}{lrrcrrr}
\hline
Scale & TPP & GPUs & Seqs/GPU $\times$ accum. & Global bsz (seqs) & Tokens/step & Steps \\
\hline
300M & 20  & 4   & $8 \times 1$  & 32  & 262{,}144     & 25{,}775 \\
500M & 20  & 8   & $5 \times 1$  & 40  & 327{,}680     & 29{,}880 \\
1B   & 20  & 12  & $5 \times 1$  & 60  & 491{,}520     & 39{,}360 \\
3B   & 20  & 40  & $3 \times 1$  & 120 & 983{,}040     & 55{,}632 \\
6B   & 20  & 128 & $1 \times 1$  & 128 & 1{,}048{,}576 & 115{,}620 \\
\hline
300M & 100 & 4   & $4 \times 5$  & 80  & 655{,}360     & 51{,}550 \\
500M & 100 & 16  & $6 \times 1$  & 96  & 786{,}432     & 62{,}250 \\
1B   & 100 & 12  & $12 \times 1$ & 144 & 1{,}179{,}648 & 82{,}000 \\
3B   & 100 & 44  & $3 \times 2$  & 264 & 2{,}162{,}688 & 126{,}437 \\
\hline
\end{tabular}
\caption{Batch size and schedule per scale at TPP 20 and TPP 100, for the baseline. Sequence length 8192, $\mathrm{tp\_size}=1$; all runs use NVIDIA GB300 GPUs. Global batch size is the optimal batch size for the token budget, realized via data parallelism and gradient accumulation. The other methods use the same batch size but train for slightly more steps, since their parameter count is higher (about $1\%$ more for mHC ($n{=}4$) and $10$--$17\%$ more for Gated Residual ($n{=}4$) at 20 TPP).}
\label{tab:v61_batch_schedule}
\end{table}

\paragraph{Data-scaling runs.}
The 500M data-scaling runs (\Cref{fig:tpp100-data-scaling}, right) use a peak learning rate of $3\times10^{-3}$ and the same global batch at every horizon (96 sequences, 786{,}432 tokens per step), using 4 or 16 GPUs with gradient accumulation. Unlike the other runs, their warmup is fixed at 6{,}225 steps rather than $10\%$ of training: this is $10\%$ of the 100 TPP run, and $5\%$, $3.3\%$, and $2\%$ of the 200, 300, and 500 TPP runs. The cosine decay then runs to $3\times10^{-10}$ at the end of each run. The weight decay is likewise fixed at $2.19\times10^{-4}$, the value the formula above gives for the 100 TPP run. The number of training tokens is computed from the baseline's parameter count, so at a given horizon every method trains for the same number of steps: 62{,}250, 124{,}500, 186{,}750, and 311{,}250 steps for 100, 200, 300, and 500 TPP.

\section{Additional Experiments}

\subsection{DenseFormer}
\label{app:denseformer}

\begin{figure}[h]
    \centering
    \includegraphics[width=0.5\linewidth]{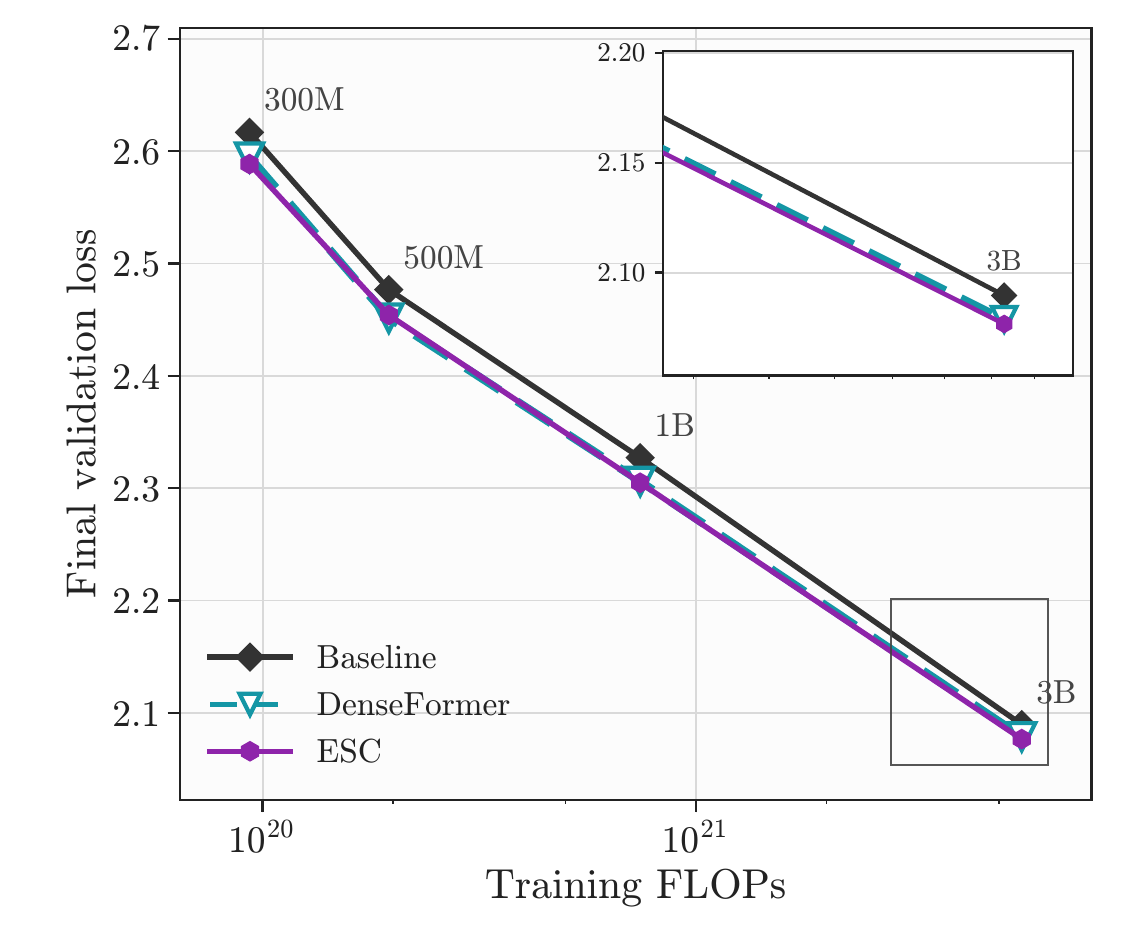}
    \caption{Final validation loss versus training FLOPs for the baseline, DenseFormer, and ESC at 100 tokens per parameter, from 300M to 3B parameters.}
    \label{fig:denseformer}
\end{figure}

We also train DenseFormer \citep{pagliardini2024denseformerenhancinginformationflow} at 100 tokens per parameter. We use the $1{\times}1$ configuration: dilation $k=1$ and period $p=1$, i.e.\ a depth-weighted average (DWA) after every block, each aggregating over the current and all previous block outputs, together with the input embedding. The DWA is applied once to the block output, with sources entering unnormalized and a standard pre-norm stream between attention and FFN sublayers. We initialize the weights as zero-initialized deltas around a fixed identity, $\alpha_{i,j} = \mathbf{1}[j{=}i] + \tilde{\alpha}_{i,j}$, so the model is exactly the baseline at initialization. DenseFormer improves over the baseline at every scale and reaches a similar loss to ESC (\cref{fig:denseformer}).

\subsection{Data scaling}
\label{app:data_scaling}

\begin{figure}[h]
    \centering
    \includegraphics[width=\linewidth]{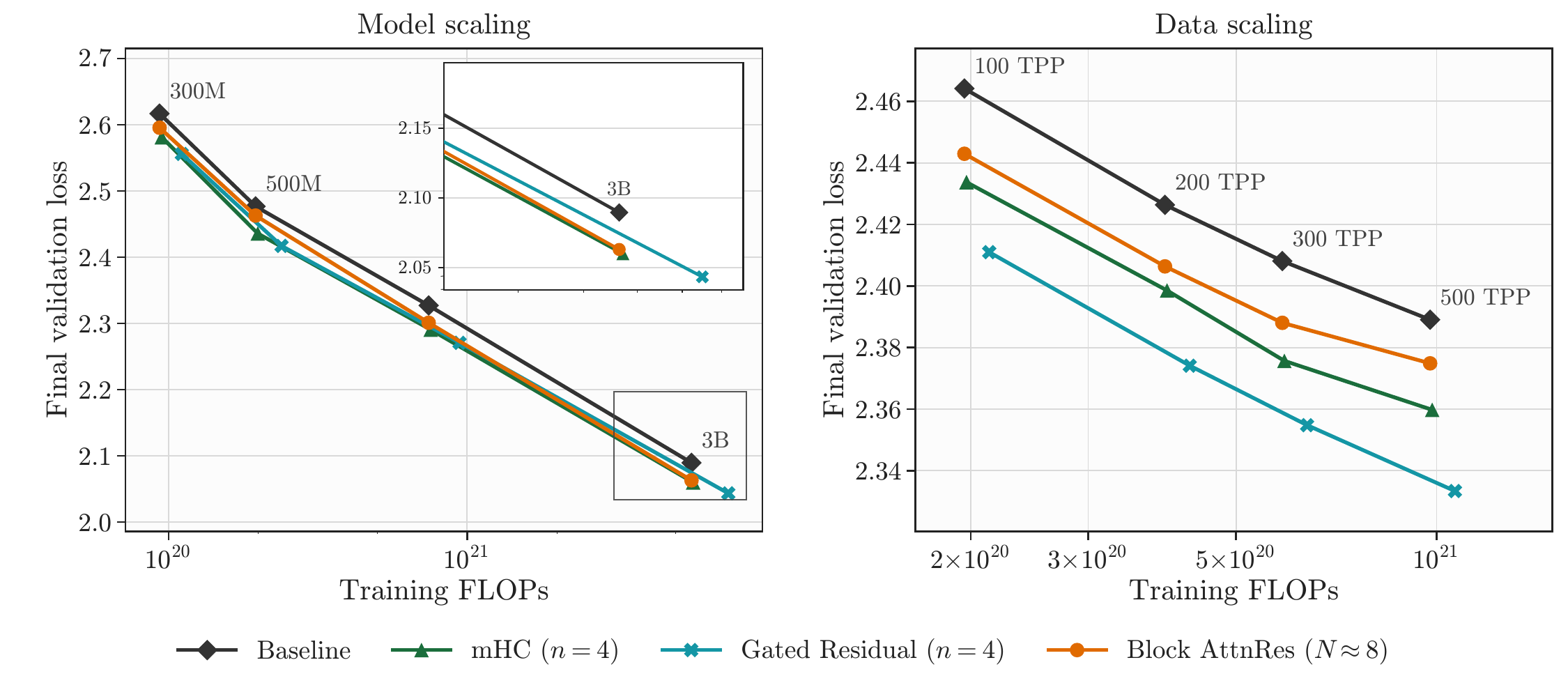}
    \caption{Final validation loss versus training FLOPs. \textbf{Left:} model scaling at 100 tokens per parameter, from 300M to 3B parameters, using each method's best learning rate. \textbf{Right:} data scaling for 500M-parameter models trained for 100 to 500 tokens per parameter, all at a peak learning rate of $3\times10^{-3}$.}
    \label{fig:tpp100-data-scaling}
\end{figure}

We train 500M-parameter models of each method for 100, 200, 300 and 500 tokens per parameter, and models from 300M to 3B parameters at 100 tokens per parameter (\cref{fig:tpp100-data-scaling}). At 100 tokens per parameter, mHC, Gated Residual, and Block AttnRes save 17\%, 12\%, and 7\% of training compute at 500M parameters, and 27\%, 25\%, and 19\% at 1B.

\subsection{Two- versus four-stream residuals with ESC}
\label{app:stream-gap}

\Cref{tab:gr-esc-gap} compares two-stream Gated Residual, with and without ESC, against four streams at each model size. Since two-stream models use 10--13\% fewer FLOPs than four-stream models of the same size, we report the gaps relative to the four-stream scaling curve at matched training FLOPs. At small scale, plain two-stream GR is below the four-stream curve (by 0.003--0.011 up to 1B at 20 TPP and at 500M at 100 TPP), and adding ESC does not help: it is 0.002--0.007 worse than plain $n{=}2$, which is close to run-to-run variation. This advantage disappears with scale: at 3B, two streams are level with four at both horizons, and at 1B and 100 TPP they are 0.009 behind. With ESC, the two-stream model is below the four-stream curve at every size from 500M (by 0.004--0.009), including 6B.

\begin{table}[h]
\centering
\caption{Two- versus four-stream Gated Residual, with and without ESC, at each variant's best learning rate. The last two columns give each two-stream model's final loss minus the GR ($n{=}4$) scaling curve at the same training FLOPs; negative is better. There is no plain GR ($n{=}2$) run at 6B. Some best learning rates are at the edge of their sweep, including GR ($n{=}2$) + ESC at 500M and 3B (20 TPP; a single learning rate at 6B) and GR ($n{=}4$) at 3B (100 TPP).}
\label{tab:gr-esc-gap}
\small
\resizebox{0.85\linewidth}{!}{\begin{tabular}{llccccc}
\toprule
 & & \multicolumn{3}{c}{Final validation loss} & \multicolumn{2}{c}{At matched FLOPs} \\
\cmidrule(lr){3-5}\cmidrule(lr){6-7}
TPP & Size & GR ($n{=}4$) & GR ($n{=}2$) & GR ($n{=}2$) + ESC & $n{=}2$ gap & ($n{=}2$ + ESC) $-$ ($n{=}4$) \\
\midrule
20 & 300M & 2.7219 & 2.7344 & 2.7405 & $-$0.003 & +0.004 \\
20 & 500M & 2.5847 & 2.5942 & 2.5964 & $-$0.008 & $-$0.006 \\
20 & 1B & 2.4150 & 2.4193 & 2.4254 & $-$0.010 & $-$0.004 \\
20 & 3B & 2.1574 & 2.1757 & 2.1685 & +0.001 & $-$0.006 \\
20 & 6B & 2.0183 & -- & 2.0241 & -- & $-$0.007 \\
\midrule
100 & 500M & 2.4170 & 2.4242 & 2.4266 & $-$0.011 & $-$0.008 \\
100 & 1B & 2.2711 & 2.2928 & 2.2761 & +0.009 & $-$0.007 \\
100 & 3B & 2.0434 & 2.0609 & 2.0495 & +0.002 & $-$0.009 \\
\bottomrule
\end{tabular}
}
\end{table}

For mHC (\Cref{tab:mhc-esc-gap}), two-stream models use less than 1\% fewer FLOPs than four-stream models, so we compare at the same model size. The two-stream gap is smaller than for GR: it is at most 0.005 except at 3B and 20 TPP (0.010), and at 500M and 20 TPP two streams beat four. At 3B, adding ESC turns this 0.010 deficit into a 0.002 advantage, and from 1B upward and at 100 TPP, two-stream mHC with ESC is 0.002--0.009 below four streams. As for GR, ESC does not help at the smallest sizes: at 300M and 500M at 20 TPP it is slightly worse than plain $n{=}2$.

\begin{table}[h]
\centering
\caption{Two- versus four-stream mHC, with and without ESC, at each variant's best learning rate. $n{=}2$ gap: mHC ($n{=}2$) minus mHC ($n{=}4$) at the same model size; the last column is mHC ($n{=}2$) + ESC minus mHC ($n{=}4$). Negative is better. Since two-stream mHC uses less than 1\% fewer FLOPs than four-stream mHC, same-size and matched-FLOP comparisons agree. We omit sizes where plain mHC ($n{=}2$) was not swept over at least three learning rates with an interior optimum (6B at 20 TPP; 300M and 3B at 100 TPP). At 1B and 20 TPP, two learning rates tie for mHC ($n{=}2$).}
\label{tab:mhc-esc-gap}
\small
\resizebox{0.85\linewidth}{!}{\begin{tabular}{llccccc}
\toprule
 & & \multicolumn{3}{c}{Final validation loss} & & \\
\cmidrule(lr){3-5}
TPP & Size & mHC ($n{=}4$) & mHC ($n{=}2$) & mHC ($n{=}2$) + ESC & $n{=}2$ gap & ($n{=}2$ + ESC) $-$ ($n{=}4$) \\
\midrule
20 & 300M & 2.7560 & 2.7609 & 2.7631 & +0.005 & +0.007 \\
20 & 500M & 2.6119 & 2.6056 & 2.6118 & $-$0.006 & 0.000 \\
20 & 1B & 2.4356 & 2.4375 & 2.4264 & +0.002 & $-$0.009 \\
20 & 3B & 2.1718 & 2.1818 & 2.1703 & +0.010 & $-$0.002 \\
\midrule
100 & 500M & 2.4358 & 2.4381 & 2.4324 & +0.002 & $-$0.003 \\
100 & 1B & 2.2906 & 2.2924 & 2.2876 & +0.002 & $-$0.003 \\
\bottomrule
\end{tabular}
}
\end{table}

For Block AttnRes (\Cref{tab:attnres-esc-gap}), we compare $N{\approx}4$ blocks against the recommended $N{\approx}8$ at the same model size. At 20 TPP, $N{\approx}4$ matches or beats $N{\approx}8$ up to 1B parameters and is 0.003 behind at 3B, leaving little gap to close; we report Block AttnRes with ESC only at 100 TPP (\Cref{fig:attn_res_emb}). At 100 TPP, $N{\approx}4$ falls behind $N{\approx}8$ at 1B and 3B, by 0.007 and 0.009. With ESC, $N{\approx}4$ is instead 0.015 and 0.002 below $N{\approx}8$, and it is also 0.022 below at 500M, where plain $N{\approx}4$ shows no gap.

Across the three methods, the lighter configuration matches the recommended one at small scale and short training horizons. Where it falls behind, at larger scale or with longer training, adding ESC closes the gap.

\begin{table}[h]
\centering
\caption{Block AttnRes with $N{\approx}4$ versus $N{\approx}8$ blocks, with and without ESC, at each variant's best learning rate. $N{\approx}4$ gap: $N{\approx}4$ minus $N{\approx}8$ at the same model size; the last column is $N{\approx}4$ + ESC minus $N{\approx}8$. Negative is better. $N{\approx}4$ uses slightly fewer FLOPs than $N{\approx}8$, so these same-size differences slightly understate its advantage at matched compute. We have no comparable $N{\approx}4$ + ESC runs at 20 TPP, and omit 300M at 100 TPP, where neither configuration's sweep brackets its optimum. $^{\dagger}$: a single learning rate; the 3B run uses a smaller initial ESC scale (0.65).}
\label{tab:attnres-esc-gap}
\small
\resizebox{0.85\linewidth}{!}{\begin{tabular}{llccccc}
\toprule
 & & \multicolumn{3}{c}{Final validation loss} & & \\
\cmidrule(lr){3-5}
TPP & Size & $N{\approx}8$ & $N{\approx}4$ & $N{\approx}4$ + ESC & $N{\approx}4$ gap & ($N{\approx}4$ + ESC) $-$ ($N{\approx}8$) \\
\midrule
20 & 300M & 2.7725 & 2.7661 & -- & $-$0.006 & -- \\
20 & 500M & 2.6389 & 2.6314 & -- & $-$0.008 & -- \\
20 & 1B & 2.4453 & 2.4419 & -- & $-$0.003 & -- \\
20 & 3B & 2.1851 & 2.1884 & -- & +0.003 & -- \\
\midrule
100 & 500M & 2.4629 & 2.4600 & 2.4413 & $-$0.003 & $-$0.022 \\
100 & 1B & 2.3010 & 2.3076 & 2.2860$^{\dagger}$ & +0.007 & $-$0.015 \\
100 & 3B & 2.0631 & 2.0720 & 2.0612$^{\dagger}$ & +0.009 & $-$0.002 \\
\bottomrule
\end{tabular}
}
\end{table}

\subsection{Learning-rate sensitivity and seed variance}
\label{app:lr-seed}

\begin{figure}[h!]
    \centering
    \includegraphics[width=0.9\linewidth]{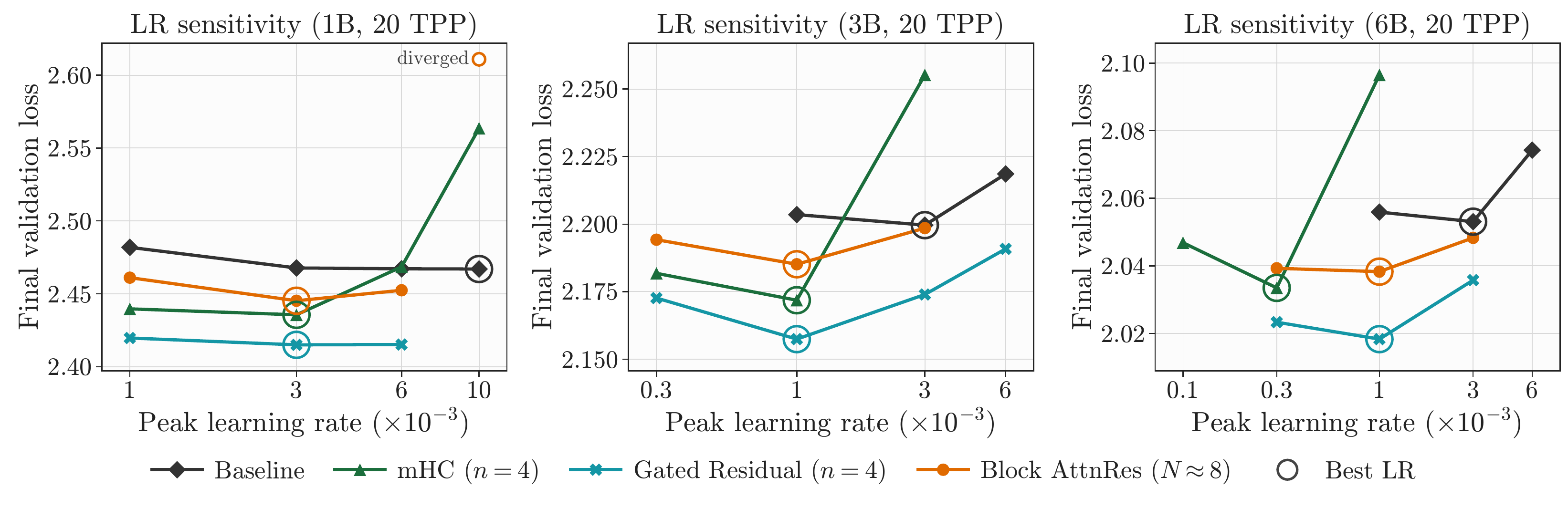}
    \caption{Final validation loss versus peak learning rate at 20 TPP for 1B, 3B, and 6B models. Rings mark each method's best learning rate; the hollow marker at 1B marks a diverged run (Block AttnRes at $10^{-2}$).}
    \label{fig:lr-sensitivity}
\end{figure}

\Cref{fig:lr-sensitivity} shows the learning-rate sweeps at 20 TPP for the baseline and the three base methods at 1B, 3B, and 6B parameters; the learning rates tried at every scale are listed in \Cref{tab:lr-sweeps}.

\paragraph{Seed variance.}
We train the baseline, mHC ($n{=}4$), Gated Residual ($n{=}4$), and Block AttnRes ($N{\approx}8$) with three seeds each at 500M parameters and 100 TPP, varying both initialization and data order. Final loss varies across seeds by 0.007--0.015 for every method (baseline 0.008), but this variation is partly shared: the seed that gives the baseline its lowest loss does so for every method. Each method's gap to the baseline at the same seed varies less, by at most 0.01 across seeds (mHC $-0.031$ to $-0.038$, Gated Residual $-0.054$ to $-0.056$, Block AttnRes $-0.012$ to $-0.022$), and every method improves on the baseline at every seed. All other runs in the paper use a single seed, shared across methods.

\clearpage

\subsection{Learned use of the token embedding}
\label{app:embedding-use}

The original papers each report that their method makes substantial use of the token embedding or of early-layer outputs \citep{zhu2025hyperconnections,team2026attention,qwen2026qwen38next}. We check this in our trained models, using the final 20 TPP checkpoints at 500M, 3B, and 6B parameters and a fixed held-out batch of 131k tokens.

\begin{figure}[h]
    \centering
    \includegraphics[width=0.9\linewidth]{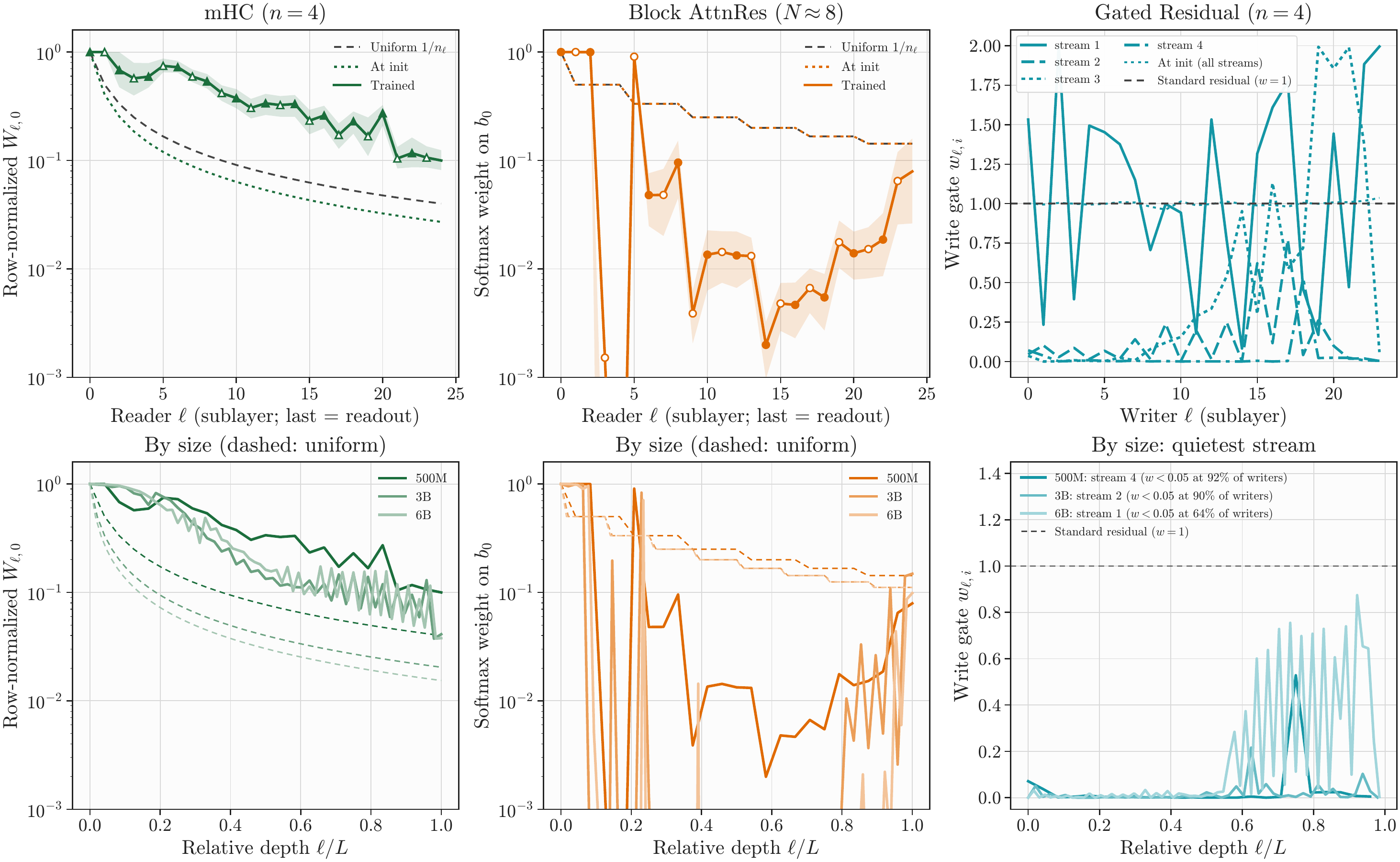}
    \caption{Use of the token embedding by depth at 20 TPP, trained (solid) versus initialization (dotted) and, for mHC and Block AttnRes, the uniform share over available sources (dashed). \textbf{Left:} mHC ($n=4$), row-normalized unrolled coefficient of the embedding. \textbf{Middle:} Block AttnRes, softmax weight on the embedding source $b_0$ ($N=6$ at 500M, $N=8$ at 3B and 6B). \textbf{Right:} Gated Residual ($n=4$) write gates per stream; the bottom panel shows each size's quietest stream. Top row: 500M; bottom row: 500M, 3B, and 6B against relative depth.}
    \label{fig:embedding-weight}
\end{figure}

\paragraph{Routing coefficients.} mHC learns to weight the embedding heavily: unrolling its read, write, and mixing coefficients, the embedding's row-normalized coefficient is 2--7$\times$ the uniform share at every depth and size, whereas at initialization it is below uniform (\Cref{fig:embedding-weight}). Block AttnRes does not: past the first block, its softmax weight on the embedding source is far below uniform (0--0.2$\times$, also at 100 TPP from 500M to 3B), and each sublayer attends mostly to the most recent block. Gated Residual learns an embedding-carrying stream: since every stream starts as a copy of the embedding and streams never mix, a stream with near-zero write gates keeps carrying it. One of the four streams has write gates below 0.05 at over 90\% of sublayers at 500M and 3B, and at 64\% at 6B, compared with gates near 1 at initialization.

\paragraph{Share of the input.} Coefficients ignore source norms, and sublayer outputs grow much larger than the embedding, so we also decompose each sublayer's input exactly into per-source contributions and measure the embedding's share $\|c_0\|/\sum_j\|c_j\|$. In the middle and late layers at 500M, the embedding makes up 0.1--0.2\% of the baseline's input, versus 5--8\% for Gated Residual, 3--6\% for ESC, and 0.4--0.9\% for mHC, while Block AttnRes is at or below the baseline.

Overall, Gated Residual preserves a substantial embedding component throughout the network, mHC routes toward the embedding but its contribution is diluted by the growing sublayer outputs, Block AttnRes does not emphasize it, and ESC gives each layer an embedding share comparable to Gated Residual's at negligible computational cost.

\section{Training overhead}
\label{app:train-overhead}

\paragraph{Setup.}
We measure the training step time and peak memory of each method at 6B
parameters in our training configuration of the TPP20 runs
(\Cref{fig:scaling_survey}): 128 NVIDIA GB300 GPUs (32 nodes) with fully sharded data
parallelism, 8192 tokens per GPU per step, \texttt{torch.compile}, bf16, and no
activation checkpointing. Each method uses the same data, optimizer and
parallelism as the baseline and differs only in the model. We run 500 steps
without evaluation and report the median step time over steps 150--500 (after
compilation and warm-up) and the peak allocated memory per GPU. We run the
methods back to back in a single allocation.
Repeated measurements of the same implementation in different allocations
agree to within one point for all but one configuration (2.4 points), so differences of about a point between implementations
measured in different allocations are not significant. GR ($n{=}2$) + ESC was measured in a separate allocation. To make it comparable with the other methods, we rescale its step time by the ratio of step times in the two allocations for a configuration measured in both (an earlier GR ($n{=}2$) variant, $+16.0\%$ in that allocation versus $+17.6\%$ in the main one); its memory overhead needed no adjustment.

\paragraph{Scaling.} To measure how these overheads change with model size, we also measure the fastest implementation of each method at 6B, 11B, and 30B parameters (\Cref{tab:train-overhead-scale}), each against a baseline measured in the same job, on 128 GB300 GPUs with 8192 tokens per GPU at every size. The 11B and 30B models extend the 6B shape at the same width-to-depth ratio. The reference implementations and the optimizations in \Cref{app:train-overhead-opt} are measured at 6B; the 30B overheads are the ones used for the wall-clock comparison in \Cref{fig:overhead-adjusted-savings}.

\begin{table}[h]
\centering
\caption{Training overhead (\%) at 6B relative to the baseline (baseline row:
absolute step time and peak memory per GPU), for a reference (plain PyTorch) implementation and
the fastest implementation of each method
(\Cref{app:train-overhead-opt}). Time: step time; memory: peak allocated memory
per GPU.}
\label{tab:train-overhead}
\small
\resizebox{\columnwidth}{!}{\begin{tabular}{l|rr|lrr}
\hline
 & \multicolumn{2}{c|}{Reference} & \multicolumn{3}{c}{Optimized} \\
 & Time & Memory & Implementation & Time & Memory \\
\hline
Baseline & \multicolumn{2}{c|}{} & & 0.455\,s & 48.2\,GiB \\
\hline
mHC ($n{=}4$) & +41 & +134 & tiled proj. & +18 & +43 \\
Block AttnRes ($N{=}8$) & +74 & +101 & two-phase, compiled & +7 & +12 \\
GR ($n{=}4$) & +27 & +92 & packed & +22 & +92 \\
\hline\hline
\rule{0pt}{2.8ex}ESC & \multicolumn{2}{c|}{--} & -- & +1 & +0 \\
mHC ($n{=}2$) + ESC & +29 & +100 & tiled proj. & +11 & +26 \\
GR ($n{=}2$) + ESC & +16 & +47 & packed & +14 & +48 \\
Block AttnRes ($N{=}4$) + ESC & \multicolumn{2}{c|}{--} & two-phase, compiled & +6 & +9 \\
\hline
\end{tabular}
}
\end{table}

\begin{table}[h]
\centering
\caption{Training overhead (\%) of the fastest implementation of each method at 6B, 11B, and 30B parameters, relative to a baseline measured in the same job (baseline row: absolute step time and peak memory per GPU). All sizes use 128 GB300 GPUs (32 nodes) with 8192 tokens per GPU. Model shapes: $d{=}4096$ and 32 layers (6B), $d{=}5120$ and 40 layers (11B), and $d{=}7168$ and 56 layers (30B). $^{*}$: GR ($n{=}4$) runs out of memory at 30B with 8192 tokens per GPU; we estimate its overhead from a run with 4096 tokens per GPU (step time 17.9--19.9\%, memory 86--92\%). $^{\dagger}$: measured as 12.7\% in a separate allocation and rescaled to the allocation of the other 6B measurements (\Cref{app:train-overhead}); GR ($n{=}4$) at 6B was also measured in a separate allocation, so comparisons with it are accurate to 1--2 points.}
\label{tab:train-overhead-scale}
\small
\resizebox{\columnwidth}{!}{\begin{tabular}{ll|rrr|rrr}
\hline
 & & \multicolumn{3}{c|}{Step time} & \multicolumn{3}{c}{Peak memory} \\
Method & Implementation & 6B & 11B & 30B & 6B & 11B & 30B \\
\hline
Baseline & & 0.455\,s & 0.759\,s & 1.674\,s & 48.2\,GiB & 77.6\,GiB & 163.1\,GiB \\
\hline
mHC ($n{=}4$) & tiled proj. & +18.4 & +18.0 & +14.6 & +42.7 & +41.3 & +38.4 \\
Block AttnRes ($N{\approx}8$) & two-phase, compiled & +7.4 & +7.8 & +4.5 & +12.0 & +10.9 & +9.4 \\
GR ($n{=}4$) & packed & +21.9 & +24.2 & +19.2$^{*}$ & +92.1 & +90.2 & +88.9$^{*}$ \\
\hline\hline
\rule{0pt}{2.8ex}ESC & -- & +0.7 & +0.8 & +0.4 & +0.4 & +0.3 & +0.2 \\
mHC ($n{=}2$) + ESC & tiled proj. & +11.4 & +9.8 & +6.6 & +25.7 & +24.9 & +23.1 \\
GR ($n{=}2$) + ESC & packed & +14.3$^{\dagger}$ & +13.4 & +11.4 & +47.5 & +46.5 & +44.0 \\
Block AttnRes ($N{\approx}4$) + ESC & two-phase, compiled & +6.1 & +6.6 & +3.5 & +9.4 & +8.9 & +8.1 \\
\hline
\end{tabular}
}
\end{table}

\paragraph{Summary.}
At 30B, Block AttnRes is the computationally cheapest base method to train ($+4.5\%$ step time, $+9\%$ memory), ESC adds no measurable computational cost, and mHC and GR cost $+15\%$ and about $+19\%$ in step time at $n{=}4$ (\Cref{tab:train-overhead-scale}). From 6B to 30B, the step-time overhead of mHC ($n{=}4$) decreases from $+18\%$ to $+15\%$ and that of Block AttnRes from $+7\%$ to $+4.5\%$, whereas that of GR ($n{=}4$) stays near $+20\%$; memory overheads decrease slightly for all methods. Block AttnRes with $N{\approx}4$ and ESC is only slightly computationally cheaper than $N{\approx}8$, since most of its computational cost is in the per-layer intra-block computation, which does not depend on $N$. Going from $n{=}4$ to $n{=}2$ streams with ESC removes about 40\% of mHC's step-time overhead at 6B and about 55\% at 30B ($+15\%$ to $+7\%$). For GR, the same change removes about 40\% of the step-time overhead at 30B (about $+19\%$ to $+11\%$) and about half of the memory overhead ($+89\%$ to $+44\%$).

\subsection{Optimizations per method}
\label{app:train-overhead-opt}

All methods are compiled per transformer block with Inductor, as in the
baseline. Beyond this, each method uses its own kernels, following the
optimizations recommended by its authors where they apply to our setting. The
kernels share parameters and checkpoints with the training runs and are
numerically equivalent to them up to bf16 rounding. All measurements in this subsection are at 6B. The same kernels are used
for inference, with the changes described in \Cref{app:inference-opt}.

\paragraph{mHC.}
\citet{xie2026mhcmanifoldconstrainedhyperconnections} describe fused kernels for computing the mapping coefficients
and for applying them, activation recomputation, and pipeline-parallel
communication overlap. Since we use mHC-lite \citep{yang2026mhclitedontneed20}, the
Sinkhorn--Knopp kernel is not needed. Our training runs used an RMSNorm followed
by a single combined projection for all coefficients, plus a fused kernel that
computes the layer input and the mixed residual streams in one read of the
$n$-stream state ($+21\%$ step time, $+76\%$ memory at $n{=}4$). The fastest
training path replaces the projection with a single-pass coefficient kernel,
which reads the state once on tensor cores, computing the projection and the RMS
together and applying $1/\mathrm{rms}$ after the matmul with the norm gain
folded into the projection, and with a matching single-pass backward kernel that
computes the gradients of the state and of the projection weights in one read of
the state and the output gradient. This lowers the overhead to $+18\%$ and saves
16\,GiB per GPU of activations kept for the backward pass. At $n{=}2$ the same
kernels give $+11\%$, versus $+15\%$ with the training runs' implementation. We
also implemented the paper's split into a read-only pre-mapping kernel and a
fused post-mapping kernel that applies the residual mapping, the branch write,
and the residual merge together, avoiding writing and re-reading the mixed
streams. However for our setting we found this slightly slower in training ($+23\%$ at $n{=}4$). We do not use activation
recomputation or pipeline-parallel overlap.

\paragraph{Block AttnRes.}
\citet{team2026attention} propose a two-phase computation for inference: Phase~1
batches the pseudo-queries of all $S$ layers in a block into a single attention
over the completed block representations, returning softmax statistics, and
Phase~2 handles the intra-block partial sum layer by layer and merges it with
Phase~1 through an online softmax, which can be fused with surrounding
elementwise operations. For training they add cross-stage caching under
pipeline parallelism, which we do not use. We also train with the two-phase
computation, using Triton kernels ($+12\%$). Two further changes reduce this to
$+7\%$. First, the batched Phase~1 output of a block is split into its
per-layer rows once, instead of being sliced separately in each layer. Second, Phase~1
is compiled as a single graph, so that Inductor fuses the elementwise operations
around it. Neither change affects the result beyond bf16 rounding. The optimized implementation greatly reduces the plain Pytorch overhead, from ($+74\%$ step time, $+101\%$ memory), to ($+7\%$ step time, $+12\%$ memory).
\paragraph{Gated Residual (GR).}
\citet{qwen2026qwen38next} uses fused read and write kernels and, for inference,
stores the residual state in FP8 (\Cref{app:inference-opt}). In our
implementation, packing projections helped more than hand-written fused kernels,
presumably because Inductor already fuses most of the elementwise operations
around the projections. First, controller projections that share an input are
packed into single matrix multiplications: the read down-projection with the
write projection (both read the normalized state). Second, the input gradient of the write projection, which has only
$n$ outputs, is computed as a broadcast sum that Inductor fuses with the
surrounding operations, instead of as a matrix multiplication with inner
dimension $n$, which ran about three times slower than a memory-bound pass.
Together these reduce the overhead from $+27\%$ to $+22\%$ at $n{=}4$. We also
implemented fused Triton kernels for the grouped normalization, gated read and
gated write.  The forward kernels are slower than the compiled PyTorch path ($+33\%$ at $n{=}4$), and the fused backward did not beat the packed PyTorch backward: for GR ($n{=}2$) + ESC, measured in the same allocation, it adds $13.6\%$ to the step time against $12.7\%$ for the packed one, and $55.8\%$ to memory against $47.5\%$, since it keeps the normalized state for the backward pass (at $n{=}4$ the two were measured in different allocations and are within noise). Part of GR's computational cost comes from its low-rank controller, which adds $15\%$ ($n{=}4$) and $7\%$ ($n{=}2$) to the baseline's parameters at 3B ($17\%$ and $8\%$ at 6B). This fraction does not shrink with dense scale, because the controller rank grows with $d$.

\paragraph{ESC.}
ESC adds one normalized embedding term per layer, with a scalar gain per layer
and a shared normalization gain ($\approx$3k parameters at 3B). It needs no
dedicated kernels; its training overhead is $+1\%$ in step time and below 1\% in
memory.

\section{Inference overhead}
\label{app:overhead}

\paragraph{Setup.}
We measure inference latency of each method relative to the baseline at 6B and
30B parameters, using the 6B architecture of the TPP20 runs in
\cref{fig:scaling_survey} and the 30B architecture of \Cref{tab:train-overhead-scale}. All measurements are on a single NVIDIA GB300 GPU in bf16 with
random weights. \emph{Prefill}
uses \texttt{torch.compile} and performs a forward pass over $B$ sequences of 8192 tokens,
computing logits for the last token only. \emph{Decode} first prefills a
2048-token context into a static-shape KV cache and then times single-token
decoding steps; the step is compiled as a single graph and replayed from a CUDA
graph, attending over a fixed 2304-slot cache with a mask. We report the median
over 10 trials of 200 decoding steps (prefill: 5 trials of 20 forward passes).
We run every (method, batch size) decoding measurement in
a fresh process and run each complete set of methods on a single GPU, with the
baseline measured three times per set (which
agree to within 1\%), and compute each overhead against the baseline on the same
GPU. Each set is repeated on a second GPU, and $\pm$ is half the range over the
two repetitions (omitted when below one point). At 30B, the methods are split into two sets, each run on its own pair of GPUs with its own baselines; the baseline row gives the mean over all four GPUs.

\begin{table*}[h]
\centering
\caption{Inference latency overhead (\%) relative to the baseline, using the
fastest implementation of each method (baseline row: absolute latency in ms).
Prefill: $B$ sequences of 8192 tokens; decode: one token per sequence for batch
size $B$ with a 2048-token context. Which implementation is fastest depends on
the method and/or the regime (\Cref{app:overhead-mhc,app:overhead-gr}).
At 6B, Block AttnRes ($N{=}4$) + ESC was measured in separate sets (with their own
baselines); its decoding overhead in those sets is 4--5 points below that of
Block AttnRes ($N{=}8$) measured alongside it, at all batch sizes.}
\label{tab:inference-overhead}
\small
\resizebox{\textwidth}{!}{\begin{tabular}{l|rr|rrr|rr|rrr}
\hline
 & \multicolumn{5}{c|}{6B} & \multicolumn{5}{c}{30B} \\
 & \multicolumn{2}{c|}{Prefill} & \multicolumn{3}{c|}{Decode} & \multicolumn{2}{c|}{Prefill} & \multicolumn{3}{c}{Decode} \\
Batch & $1{\times}8$k & $4{\times}8$k & 1 & 16 & 128 & $1{\times}8$k & $4{\times}8$k & 1 & 16 & 128 \\
\hline
Baseline (ms) & 107.8 & 407.8 & 3.48 & 3.99 & 6.74 & 431.2 & 1708.7 & 11.80 & 12.60 & 19.28 \\
\hline
mHC ($n{=}4$) & +16{\scriptsize$\pm$1} & +13 & +26 & +24 & +21 & +5 & +5 & +14 & +14 & +15 \\
Block AttnRes ($N{=}8$) & +9 & +9 & +10{\scriptsize$\pm$1} & +9 & +12 & +5 & +4 & +7 & +6 & +7{\scriptsize$\pm$1} \\
GR ($n{=}4$) & +21 & +20 & +32{\scriptsize$\pm$1} & +29 & +21 & +19 & +20 & +35 & +33 & +21 \\
\hline\hline
\rule{0pt}{2.8ex}ESC & $-$2 & $-$3 & +1 & 0 & 0 & $-$3 & $-$3 & 0 & 0 & 0 \\
mHC ($n{=}2$) + ESC & +8 & +5 & +27 & +26 & +17 & +4 & +2 & +14 & +15 & +12 \\
Block AttnRes ($N{=}4$) + ESC & +6 & +6 & +9 & +9 & +8{\scriptsize$\pm$2} & +1 & +1 & +7 & +6 & +8 \\
GR ($n{=}2$) + ESC & +9 & +6 & +23 & +22 & +16 & +4 & +4 & +21 & +22 & +14 \\
\hline
\end{tabular}
}
\end{table*}

\paragraph{Summary.}
Block AttnRes has the lowest overhead of the base methods in every regime (tied with mHC ($n{=}4$) for $1{\times}8$k prefill at 30B), ESC adds no measurable
overhead, and mHC and GR fall in between. At 30B, Block AttnRes adds 4--5\% in prefill and 6--7\% in decoding.
From 6B to 30B, the overheads of mHC and Block AttnRes decrease in every regime, most visibly for mHC ($n{=}4$), whose prefill overhead falls from $+13$--$16\%$ to $+5\%$ and whose decoding overhead roughly halves at batch sizes 1 and 16:
part of each method's computational cost is a roughly fixed number of additional
small kernels per layer, which matters less as the baseline step gets longer. The overhead of GR ($n{=}4$) is roughly unchanged (about $+20\%$ in prefill and $+21$--$35\%$ in decoding): small-batch decoding is bound by reading the weights, and GR's controller adds a fraction of the parameters that does not shrink with scale (\Cref{app:train-overhead-opt}). Using $n{=}2$ streams with
ESC lowers the prefill overhead of mHC and GR relative to $n{=}4$, by about half to two-thirds for both at 6B, and at 30B from $+19$--$20\%$ to $+4\%$ for GR, while mHC ($n{=}4$) already adds only $+5\%$. In decoding, it lowers the overhead of GR at both sizes, but that of mHC only at batch size 128 (from $+21\%$ to $+17\%$ at 6B and from $+15\%$ to $+12\%$ at 30B); at smaller batch sizes the two are within 2 points. Block AttnRes with $N{=}4$ blocks and
ESC is computationally cheaper than with $N{=}8$ in prefill, by 3 points at 6B and 3--4 points at 30B, and in decoding by 4--5 points at 6B when measured alongside it; at 30B, the two decode at the same speed to within a point.
These numbers are specific to dense models; see the discussion of MoE models in
\Cref{sec:discussion_results}.

\subsection{Inference-specific changes}
\label{app:inference-opt}

All methods share the same generic inference path: \texttt{torch.compile}
(Inductor) for prefill and a static KV cache with full-graph compilation and
CUDA-graph replay for decoding, with cuDNN scaled-dot-product attention over the
masked cache. Each method uses the kernels described in
\Cref{app:train-overhead-opt}, with the following differences.

\paragraph{mHC.}
\label{app:overhead-mhc}
The split pre-/post-mapping kernel, which is slower in training, gives the
fastest prefill, together with the single-pass coefficient kernel. Decoding
calls process few tokens, and for $n{=}4$ the split's extra launch outweighs the saved
traffic below 256 tokens per call, and the coefficient state is too wide for the
single-row coefficient kernel. For $n{=}2$ the single-pass coefficient kernel
also applies when decoding at 6B ($nd = 8192$) and helps at moderate batch sizes; at 30B ($nd = 14336$) the state is too wide for it, so mHC ($n{=}2$) + ESC computes the coefficient projection with a PyTorch matrix multiplication.  Relative to a
plain PyTorch implementation, these kernels reduce the 3B prefill overhead from
$+57\%$ to $+23\%$ ($B{=}1$).

\paragraph{Block AttnRes.}
We use the two-phase kernels for KV-cached inference, together with chunked prefill. \citet{team2026attention} further overlap
Phase~1 with the computation of the first layer in each block, and shard block
representations along the sequence across tensor-parallel devices for
long-context prefill; sequence sharding does not apply to single-GPU inference.
We implemented the Phase~1 overlap, but it
increased 3B decoding latency by 5--9\% in our setting: at decoding batch sizes,
Phase~1 takes only $\approx$11\,$\mu$s per block ($\approx$15\% of Block
AttnRes's decoding overhead), less than the computational cost of the additional
synchronization and of running Phase~1 outside the compiled graph. We therefore
report the non-overlapped implementation. The two-phase kernels are the fastest
implementation in every regime; relative to a plain PyTorch implementation they
reduce the 3B prefill overhead from $+48\%$ to $+14\%$ ($B{=}1$). Our overheads
are higher than the $<2\%$ end-to-end inference overhead reported by
\citet{team2026attention}, which was measured on a Mixture-of-Experts model with
hybrid linear/MLA attention (Kimi Linear, 48B total / 3B activated parameters,
54 layers) with $S{=}16$ block size.

\paragraph{Gated Residual (GR).}
\label{app:overhead-gr}
For inference, the packed controller weights are laid out once,
avoiding a per-call weight concatenation, which costs an extra read of the
controller weights in weight-bandwidth-bound decoding. Packed projections rather than the fused variants are
the fastest implementation of both GR configurations in every regime. We did not implement the FP8 (E4M3) residual state
as described by \citet{qwen2026qwen38next} as it is orthogonal to the main GR method.

\paragraph{ESC.}
ESC's measured inference overhead is between $-3\%$ and $+1\%$ in all regimes
(the slightly negative prefill values likely reflect differences in the compiled
graph rather than a speedup).

\section{Additional Evaluations}
\label{appendix:evals}

In addition to validation loss, we report bits per byte (BPB) on held-out DCLM data \citep{li2024datacomplm}: the total next-token negative log-likelihood of the held-out text, converted from nats to bits and divided by the number of UTF-8 bytes that text decodes to, $\mathrm{BPB} = \frac{1}{\ln 2}\sum_i -\log p(t_i \mid t_{<i}) / N_{\mathrm{bytes}}$.

The trends match those on validation loss: every method improves on the baseline at all scales, and adding the embedding lets two-stream models match or beat their four-stream counterparts from 500M parameters.

\begin{figure}[h]
    \centering
    \includegraphics[width=\linewidth]{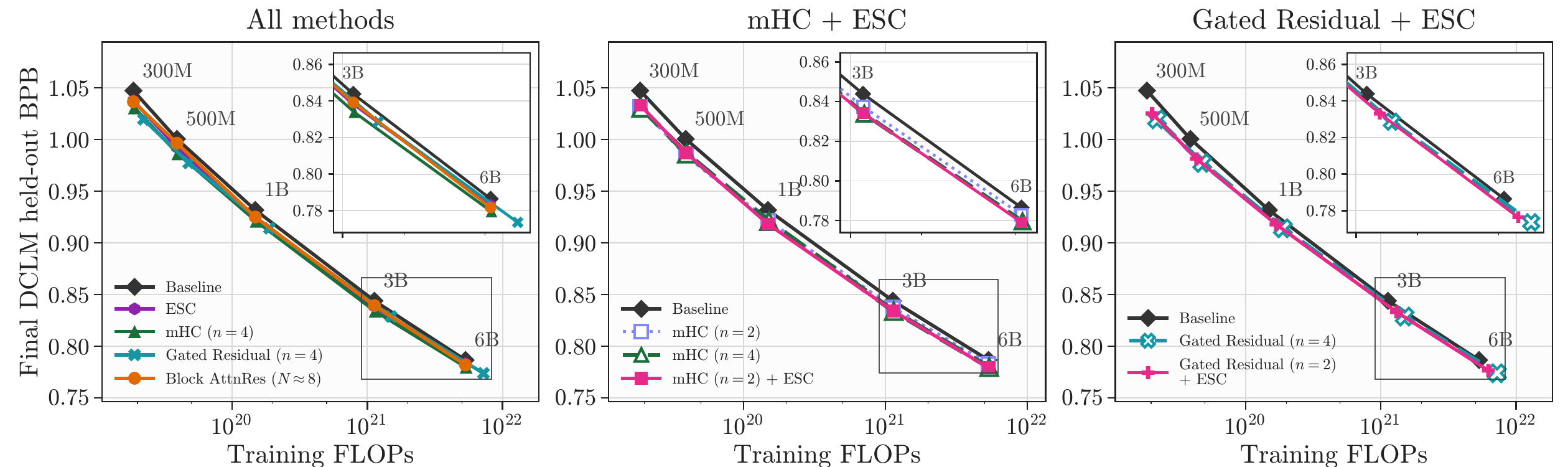}
    \caption{\textbf{Model scaling on held-out DCLM data (20 tokens per parameter).} Final bits per byte (BPB) versus training FLOPs, for models from 300M to 6B parameters; lower is better. \textbf{Left:} all base methods. \textbf{Middle:} mHC with $n=2$ streams plus embedding shortcuts (ESC), against mHC with $n=2$ and $n=4$. \textbf{Right:} Gated Residual with $n=2$ streams plus ESC, against Gated Residual with $n=4$.  }\label{fig:bpb_evals}
\end{figure}

\end{document}